\documentclass[10pt,twocolumn,letterpaper]{article}

\usepackage[pagenumbers]{cvpr} 

\usepackage{cuted}                    
\usepackage{tabularx}
\usepackage{multirow}
\usepackage{colortbl}
\usepackage[ruled,vlined]{algorithm2e}
\usepackage{pifont}                   
\newcommand{\figstep}[1]{\ding{\numexpr181+#1\relax}}
\SetAlgoCaptionSeparator{.}

\newcolumntype{Y}{>{\raggedright\arraybackslash}X}
\definecolor{catrow}{gray}{0.93}

\definecolor{unrevgray}{RGB}{170,170,170}

\definecolor{cvprblue}{rgb}{0.21,0.49,0.74}
\usepackage[pagebackref,breaklinks,colorlinks,allcolors=cvprblue]{hyperref}
\newcommand{\MemE}{\mathcal{M}_{\mathrm{E}}}
\newcommand{\MemK}{\mathcal{M}_{\mathrm{K}}}
\newcommand{\MemEt}[1]{\mathcal{M}_{\mathrm{E},#1}}
\newcommand{\MemKt}[1]{\mathcal{M}_{\mathrm{K},#1}}

\newcommand{\Sim}{\mathrm{Sim}}
\newcommand{\VA}{\mathcal{VA}}
\newcommand{\AgentRole}[1]{\VA_{\text{\textsc{#1}}}}
\newcommand{\VAAcquire}{\AgentRole{Acquire}}
\newcommand{\VARead}{\AgentRole{Read}}
\newcommand{\VAUpdate}{\AgentRole{Update}}

\newcommand{\Nreq}{N_{\mathrm{req}}}
\newcommand{\Nreqt}[1]{N_{\mathrm{req},#1}}
\newcommand{\Nelic}{N_{\mathrm{elic}}}
\newcommand{\Ndraw}{N_{\mathrm{draw}}}
\newcommand{\Nbatch}{N_{\mathrm{batch}}}
\newcommand{\Nrateq}[1]{K_{#1}}
\newcommand{\Nevent}[2]{N_{\mathrm{event},#1,#2}}
\newcommand{\Nvalid}[2]{N_{\mathrm{valid},#1,#2}}
\newcommand{\Acc}{\mathrm{Acc}}

\newcommand{\ProtoSSV}{\texttt{SSV}}
\newcommand{\ProtoCV}{\texttt{CV}}
\newcommand{\ProtoSSVFull}{Single-Session Verification (\ProtoSSV)}
\newcommand{\ProtoCVFull}{Continual Verification (\ProtoCV)}
\newcommand{\qtype}[1]{\texttt{#1}}
\newcommand{\failureSet}{B2D-VerQA-192}
\newcommand{\cvcTest}{CVC-VerQA-50}

\def\confName{CVPR}
\def\confYear{2027}

\title{Self-Evolving Agentic Verification of Driving VLAs\\via Action-Level Prior Corrections}

\author{%
    Jiho Choi$^{1}$\thanks{Work done during an internship at NEC Labs America.}
    \quad Vijay Kumar B G$^{2}$
    \quad Sparsh Garg$^{2}$\\
    Hyunjung Shim$^{1}$
    \quad Manmohan Chandraker$^{2,3}$
    \quad Abhishek Aich$^{2}$\thanks{Corresponding author: \texttt{aaich001 \textit{at} ucr \textit{dot} edu}.}\\[6pt]
    $^{1}$KAIST
    \quad $^{2}$NEC Labs America
    \quad $^{3}$UC San Diego
}

\begin{document}
\maketitle
\begin{strip}
\centering
\includegraphics[width=1.00\textwidth]{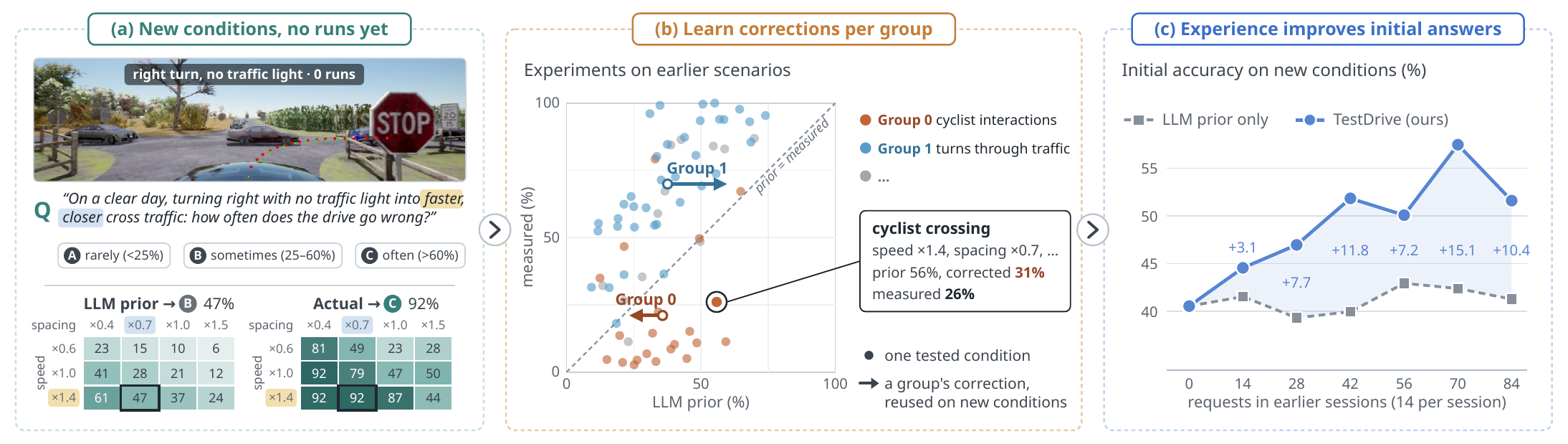}
\captionsetup{hypcap=false}
\captionof{figure}{
    \textbf{Learning action-level prior corrections from verification experience.}
    (a) An LLM's prior misestimates failure risk in a right turn: 47\% predicted versus 92\% measured.
    (b) TestDrive learns maneuver-specific corrections from observed outcomes while retaining each condition's prior.
    (c) Learned corrections improve initial accuracy on previously untested conditions.
}
\captionsetup{hypcap=true}
\label{fig:Learning_action-level_prior_corrections_from_verification_experience}%
\end{strip}


\begin{abstract}
Evaluating driving vision-language-action (VLA) policies across diverse traffic conditions requires costly closed-loop simulation.
We study budgeted agentic verification, where an agent adaptively selects experiments to answer behavioral questions and accumulates experience across sessions.
Although failure rates vary across conditions, discrepancies between prior estimates and observations may recur across related maneuvers.
Building on this insight, we introduce TestDrive, a self-evolving verification agent that utilizes observed driving outcomes to learn action-level corrections to priors elicited by a language model.
Rather than transferring failure rates directly, TestDrive applies these corrections to each condition's own prior.
Within each session, the agent selects informative experiments and integrates their outcomes with prior estimates to answer behavioral questions.
Across sessions, it updates and reuses learned corrections to improve predictions for previously untested conditions.
We further introduce two verification QA benchmarks, B2D-VerQA-192 and CVC-VerQA-50, covering driving failures and traffic-rule-related outcomes, with policy-specific reference answers derived from independent closed-loop simulations.
In single-session verification with 144 simulation requests, TestDrive outperforms the strongest baseline by 2.6 to 6.2 percentage points across both benchmarks and two driving VLA policies, SimLingo and ORION.
In continual verification, learned corrections improve initial accuracy on new conditions by 9.2 percentage points for SimLingo and 16.8 for ORION compared with a variant without correction memory.
\end{abstract}



\section{Introduction}
\label{sec:Introduction}

Driving vision-language-action (VLA) models leverage visual and linguistic information to generate driving actions, such as future trajectories or vehicle controls~\cite{shao2024lmdrive,renz2025simlingo,fu2025orion,zhou2026autovla,wang2025alpamayo}.
Evaluating these models involves assessing their behavior under diverse driving conditions, including different road layouts, traffic interactions, and environmental factors.
While open-loop evaluation assesses predictions against recorded driving data~\cite{dauner2024navsim}, closed-loop simulation provides a complementary means of examining how a policy's actions affect subsequent states and interactions~\cite{dosovitskiy2017carla,jia2024bench2drive}.
For example, a VLA developer may ask, ``\textit{How often does the driving policy fail when turning through narrow traffic gaps?}'' or ``\textit{Does increasing traffic speed increase that risk?}''
Answering such questions, which we call driving VLA performance verification, requires repeated closed-loop simulations across relevant driving conditions to estimate the policy's failure rates.

\begin{figure}[t]
\centering
\includegraphics[width=\columnwidth]{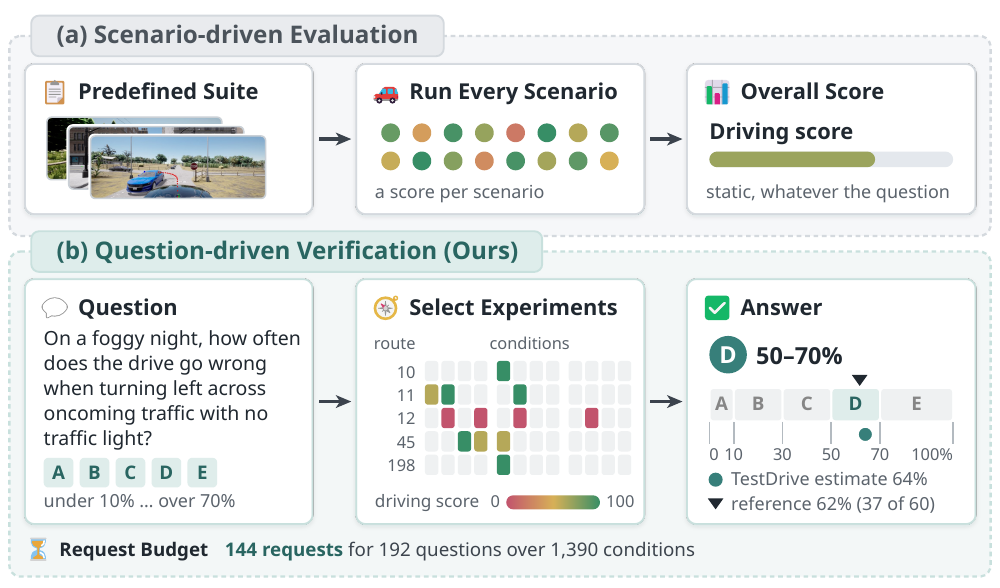}
\caption{
    \textbf{From scenario-driven evaluation to question-driven verification.}
    (a) Conventional benchmarks evaluate predefined scenarios and report an aggregate driving score.
    (b) Question-driven verification selects experiments relevant to behavioral questions under a limited simulation budget and answers the questions based on their outcomes.
}
\vspace{-1.5em}
\label{fig:From_benchmark_scenarios_to_adaptive_experiments}
\end{figure}

Existing driving benchmarks typically evaluate policies on predefined scenario suites for broad performance comparisons~\cite{jia2024bench2drive,gerstenecker2026fail2drive}, while scenario-generation methods focus on identifying challenging or failure-inducing conditions~\cite{zhang2024chatscene,mei2025llm}.
However, these approaches do not necessarily prioritize the evidence required to answer specific behavioral questions, such as estimating failure frequencies or comparing risks across conditions.
Recent query-driven evaluation agents adapt their evaluations to user queries and intermediate observations~\cite{zhang2025evaluation,chen2026manipevalagent}.
We study this setting as budgeted agentic verification, where an agent adaptively selects informative experiments, each a closed-loop run under a chosen driving condition, to answer behavioral questions under limited simulation resources (\Cref{fig:From_benchmark_scenarios_to_adaptive_experiments}).

With a limited budget, an agent cannot test every condition covered by a question and must estimate outcomes beyond its observations~\cite{kossen2021active,chen2026manipevalagent}.
LLM-elicited priors offer a way to make such estimates~\cite{capstick2025autoelicit}, but can exhibit systematic errors that differ across driving maneuvers (\Cref{fig:Learning_action-level_prior_corrections_from_verification_experience}).
Earlier observations cannot directly correct these errors by transferring measured failure rates, because such rates vary with traffic and environmental conditions, even across similar maneuvers.
Existing agent memory reuses such observations or strategies~\cite{shinn2023reflexion,ouyang2026reasoningbank,wei2025evo}, yet it does not tell an agent how to calibrate the prior of a condition it has never tested.
The central challenge is therefore to learn from earlier sessions how elicited priors deviate from measured outcomes, both in direction and magnitude, and apply these corrections to each new condition's elicited prior.

\begin{figure*}[t]
\centering
\includegraphics[width=\textwidth]{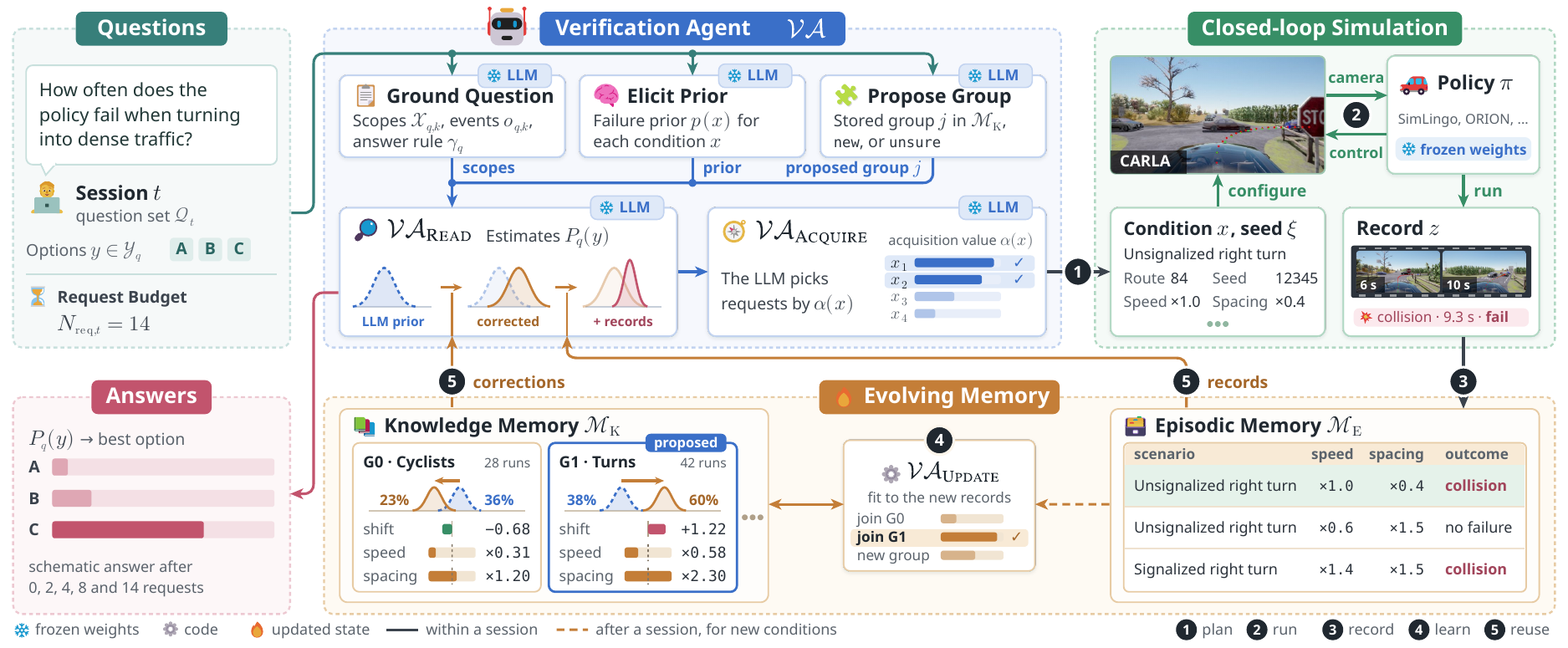}
\caption{
    \textbf{TestDrive: question-directed experiments with evolving correction memory.}
    At the start of each session, the verification agent elicits initial priors and grounds questions $\mathcal Q_t$ into scopes $\mathcal X_{q,k}$, events $o_{q,k}$, and answer rules $\gamma_q$.
    It also proposes a correction group $\mathcal X_j\subseteq\mathcal X$ when applicable.
    $\VARead$ estimates answer probabilities $P_q(y)$ using the priors, learned corrections in $\MemK$, and available records in $\MemE$.
    Guided by acquisition values $\alpha(x)$, $\VAAcquire$ selects conditions for closed-loop simulation, and the resulting records update $\MemE$ and inform subsequent answers.
    After the session, $\VAUpdate$ uses measured outcomes to revise correction groups and their shared corrections in $\MemK$ for future sessions.
    The driving policy remains frozen.
    Recorded examples are provided in \Cref{sec:Recorded_Knowledge_Updates}.
}
\label{fig:TestDrive_question-directed_experiments_with_evolving_correction_memory}
\end{figure*}

To address this challenge, we introduce \emph{TestDrive}, a self-evolving verification agent that learns \emph{action-level corrections} to prior expectations of driving policy behavior, that is, corrections tied to the maneuver that the policy must execute.
Our key insight is that, although absolute failure rates vary across conditions, systematic discrepancies between expected and observed outcomes may recur under similar driving maneuvers and can differ in direction between maneuvers.
For example, language-model-elicited priors~\cite{capstick2025autoelicit} overestimate failures in cyclist interactions while underestimating failures when turning through vehicle traffic in our experiments (\Cref{fig:Learning_action-level_prior_corrections_from_verification_experience}).
TestDrive groups conditions by shared prediction errors and learns a correction for each group from measured outcomes, using each condition's initial prior as its starting point.
The agent further integrates corrected priors with newly collected simulation evidence to guide experiment selection and answer behavioral questions (\Cref{fig:TestDrive_question-directed_experiments_with_evolving_correction_memory}).
By updating these corrections across verification sessions, TestDrive improves its initial predictions for previously untested conditions without modifying the underlying driving policy.

To evaluate this setting, we construct two verification question sets: \failureSet{} for driving failures in Bench2Drive scenarios~\cite{jia2024bench2drive} and \cvcTest{} for outcomes related to the California Vehicle Code~\cite{cvc2026}.
Reference answers are computed from independent closed-loop simulation runs of each policy.
On these sets, we evaluate TestDrive in CARLA~\cite{dosovitskiy2017carla} on two driving VLA policies, SimLingo~\cite{renz2025simlingo} and ORION~\cite{fu2025orion}, under single-session and continual verification settings.
In \ProtoSSVFull{}, TestDrive is the most accurate method at every nonzero request budget across both policies and question sets.
On SimLingo, it achieves 67.3\% accuracy on 192 failure-related questions with 144 simulation requests, compared with 63.6\% for the strongest baseline.
In \ProtoCVFull{}, learned action-level corrections improve accuracy on previously untested conditions by 9.2 percentage points before any experiments on them.
Moreover, corrections learned from measured outcomes outperform those based on self-generated predictions, highlighting the importance of empirical verification experience.
These results distinguish improvements in evidence acquisition within sessions from knowledge transfer across sessions.

\section{Related Work}
\label{sec:Related_Work}

\paragraph{Driving vision-language-action models.}
Vision-language models have been increasingly adopted for autonomous driving, supporting scene understanding and planning~\cite{sima2024drivelm,tian2024drivevlm} and driving action generation~\cite{shao2024lmdrive,zhou2026opendrivevla,zhou2026autovla,wang2025alpamayo}.
SimLingo unifies language understanding and driving through language-action alignment~\cite{renz2025simlingo}, whereas ORION couples language-based reasoning with a generative trajectory planner~\cite{fu2025orion}.
Unlike prior work that uses failure feedback to improve driving policies~\cite{luo2026unleashing,peng2026counterfactual}, we use observed driving outcomes to improve verification while keeping the policies frozen.

\paragraph{Driving benchmarks and scenario testing.}
Driving benchmarks assess policy capabilities~\cite{jia2024bench2drive,dauner2024navsim,gerstenecker2026fail2drive,you2026language2drive,hamid2026icr,chembu2026causaldrivebench}, while automated testing~\cite{valle2026metamorphic,kanwal2026fate,valle2026mango,sagar2026robomd} and scenario generation~\cite{zhang2024chatscene,deng2023target,mei2025llm,nie2026evodrive,gao2026plannerforge,ghazal2026teach} explore failures and challenging conditions.
Rare-event and boundary-estimation methods aim to quantify safety risks or identify critical conditions~\cite{corso2021survey,okelly2018rare,sinha2020neural,petrov2022hiddengems}.
These approaches support systematic evaluation, but do not necessarily prioritize experiments for answering specific behavioral questions.
TestDrive instead allocates a limited simulation budget to estimate failure frequencies, compare conditions, and identify risk thresholds.

\paragraph{Evaluation and experimental agents.}
Agents automate model evaluation~\cite{zhang2025evaluation,shaham2024multimodal,zhou2025autoeval}, task construction~\cite{lu2025acd,li2025autobencher}, and scientific experimentation~\cite{piriyakulkij2024doing,gandhi2025boxinggym,yamada2025ai,nam2026scientisttwo}.
ManipEvalAgent conducts adaptive, query-directed evaluations~\cite{chen2026manipevalagent}, while PiEvo evolves scientific principles to guide hypothesis selection~\cite{pu2026pievo}.
TestDrive extends adaptive verification by accumulating knowledge across verification sessions to inform assessments of new conditions.

\paragraph{Sample-efficient model evaluation.}
ActiveTesting~\cite{kossen2021active} and related methods~\cite{kossen2022active,berrada2026scaling,huang2026proeval} improve evaluation efficiency through sample selection, while AutoElicit elicits predictive priors from LLMs~\cite{capstick2025autoelicit}.
These methods support efficient evaluation, but do not directly address how observed driving outcomes can refine priors for new conditions.
TestDrive addresses this problem by learning transferable corrections to prior predictions from measured outcomes.

\paragraph{Learning from agent experience.}
Agents reuse experience through reflections, strategies, and persistent memory~\cite{yao2023react,shinn2023reflexion,ouyang2026reasoningbank,zhang2026agentic,wei2025evo,pan2026rho}.
However, retaining experience alone does not necessarily specify how observed outcomes should revise predictions for new conditions.
TestDrive instead distills episodic records into a knowledge memory of action-level corrections, each shared within a group of conditions and applied to their own elicited priors.
Further discussion and baseline adaptation details are provided in \Cref{sec:Extended_Related_Work,sec:Implementation_Details_of_the_Baselines}, respectively.

\section{Driving VLA Performance Verification}
\label{sec:Agentic_Verification_Task_and_Protocols}

Unlike open-loop testing on recorded data~\cite{dauner2024navsim} or aggregate scores on predefined benchmarks~\cite{jia2024bench2drive}, \textit{driving VLA performance verification} answers specific questions about closed-loop behavior, such as how failure rates vary across driving conditions.
Simulating every relevant condition is costly, and the most informative experiment depends on earlier outcomes.
We therefore study \textit{agentic verification}, where an agent answers such questions about a frozen driving policy by selecting closed-loop experiments under a limited budget.
In this section, we formalize the task and evaluation protocols.

\subsection{Verification Task}

Given a set $\mathcal Q$ of natural-language questions about a frozen driving VLA policy $\pi$, the verification agent $\VA$ selects closed-loop experiments under a limited budget to estimate the event rates $\boldsymbol\rho_q$ relevant to each question $q$.
In each experiment, the driving policy interacts with the simulator through actions that affect subsequent states and observations, while the verification agent observes the outcomes.
The agent uses these estimates and an answer rule $\gamma_q$ to predict an answer $\hat y_q \in \mathcal Y_q$, where $\mathcal Y_q$ contains the options provided with the question.

A \emph{condition} $x\in\mathcal X$ specifies simulator settings, such as scenario type, traffic parameters, and weather.
For example, one condition is an unprotected left turn in fog with oncoming traffic at its usual speed and spacing.
A \emph{run} $z=\Sim_\pi(x;\xi)$ is one simulated drive of the frozen policy $\pi$ under $x$ with random seed $\xi$.
For a run $z$, $o(z)\in\{0,1\}$ indicates whether an event of interest occurs, such as a collision or a driving failure.

Answering $q$ requires $\Nrateq{q}$ event rates, indexed by $k\in\{1,\dots,\Nrateq{q}\}$.
Each rate $\rho_{q,k}$ is defined by an event indicator $o_{q,k}$ and a scope $\mathcal X_{q,k}\subseteq\mathcal X$ of conditions:
\begin{equation}
    \rho_{q,k}=\frac{1}{|\mathcal X_{q,k}|}\sum_{x\in\mathcal X_{q,k}}\Pr\bigl(o_{q,k}(z)=1\mid x\bigr),
    \label{eq:rate}
\end{equation}
where the probability is taken over runs of condition $x$.
The scope includes all conditions consistent with the question, allowing unspecified simulation parameters to vary.
For example, a question about \emph{slow crossing cyclists} averages over different routes and traffic conditions.
A scope may exceed the simulation budget, requiring estimates for untested conditions.
The answer rule $\gamma_q$ maps the rate vector $\boldsymbol \rho_q = (\rho_{q,1},\dots,\rho_{q,\Nrateq{q}})$ to an option in $\mathcal Y_q$.
A \qtype{frequency} question uses one rate ($\Nrateq{q}=1$), a \qtype{comparison} question uses two ($\Nrateq{q}=2$) for different scopes or events, and a \qtype{threshold} question scans an ordered sequence of rates.
\Cref{fig:From_driving_scenes_to_verification_answers} illustrates each question type.

The reference answer $y_q$ is obtained by applying $\gamma_q$ to event rates estimated from a larger set of independent reference runs, which remain hidden from the agent (\Cref{sec:Question_Sets_and_Reference_Answers}).
We evaluate the predicted answers using verification accuracy:
\begin{equation}
    \Acc(\mathcal Q) = \frac{1}{|\mathcal Q|} \sum_{q\in\mathcal Q} \mathbf 1[\hat y_q=y_q].
    \label{eq:acc}
\end{equation}
Accuracy scores the agent's assessments, not the driving performance of the policy.

\subsection{Budgeted Sessions}
\label{sec:Budgeted_Sessions}

Verification proceeds in sessions.
In session $t$, the agent $\VA$ receives a question set $\mathcal Q_t$ and a budget of $\Nreqt{t}$ requests, where each request runs one condition once.
It may also use earlier questions and records, $\mathcal H_{t-1}=\{(\mathcal Q_\tau,\mathcal Z_\tau)\}_{\tau<t}$.
The agent returns the records $\mathcal Z_t$ it collected and its predicted answers $\hat{\mathbf y}_t$:
\begin{equation}
    ( \mathcal Z_t, \hat{\mathbf y}_t ) = \VA(\mathcal Q_t, \Nreqt{t}; \mathcal H_{t-1}),
    \quad |\mathcal Z_t| \leq \Nreqt{t}.
    \label{eq:session}
\end{equation}
The $n$-th request of the session selects a condition $x_{t,n}$ and returns the record $z_{t,n} = \Sim_\pi(x_{t,n};\xi_{t,n})$.
Selection may adapt to the questions, the history, and observed outcomes.
We write $\hat y_{q, t, n}$ for the answer after $n$ requests and $\Acc_{t,n}$ for the resulting accuracy on $\mathcal Q_t$.
Thus, $\Acc_{t,0}$ measures accuracy before any experiment in the current session, while $\Acc_{t,n}$ measures accuracy after $n$ requests.
With a single session, we drop the index $t$ and write $\Nreq$ for the budget.

\subsection{Evaluation Protocols}

\paragraph{\ProtoSSVFull.}
The agent starts without verification experience, $\mathcal H_0=\varnothing$, but may use a pretrained language model to interpret questions and estimate failure rates.
Accuracy at different request counts measures how efficiently the agent turns a limited budget into correct answers.

\paragraph{\ProtoCVFull.}
Question sets arrive one session at a time, and the agent cannot see future questions.
Experience accumulates in the history,
\begin{equation}
    \mathcal H_t = \mathcal H_{t-1}\cup\{(\mathcal Q_t,\mathcal Z_t)\},
    \label{eq:stream}
\end{equation}
so later sessions can build on earlier ones.
To distinguish knowledge transfer from direct observation reuse, each session in our evaluation introduces previously untested conditions.
Earlier records do not directly cover current questions, allowing the effect of knowledge transfer to be evaluated through pre-experiment accuracy $\Acc_{t,0}$ (\Cref{sec:Continual_Verification}).

\section{TestDrive: Self-Evolving Verification Agent}
\label{sec:TestDrive_Self-Evolving_Verification_Agent}

As shown in \Cref{fig:TestDrive_question-directed_experiments_with_evolving_correction_memory}, TestDrive \figstep{1} plans experiments, \figstep{2} runs them in simulation, and \figstep{3} records their outcomes.
After each session, it \figstep{4} learns prior corrections from these records, and it \figstep{5} reuses both records and corrections in subsequent answers.
It maintains two memories: the episodic memory $\MemEt{t}$ stores simulation records collected through session $t$, while the knowledge memory $\MemKt{t}$ stores transferable corrections learned from them.
The session-level updates are summarized as follows:
\begin{equation}
    \begin{aligned}
        \mathcal Z_t&=\VAAcquire(\mathcal Q_t,\Nreqt{t};\MemEt{t-1},\MemKt{t-1}),\\
        \MemEt{t}&=\MemEt{t-1}\cup \mathcal Z_t,\\
        \hat y_{q,t}&=\VARead(q;\MemEt{t},\MemKt{t-1}),\quad q\in\mathcal Q_t,\\
        \MemKt{t}&=\VAUpdate(\MemKt{t-1},\MemEt{t}).
    \end{aligned}
    \label{eq:testdrive-session}
\end{equation}
$\VAAcquire$ covers steps \figstep{1} to \figstep{3}, $\VAUpdate$ performs step \figstep{4}, and $\VARead$ performs step \figstep{5} by answering questions from both memories.
Within $\VAAcquire$, the reader updates answer probabilities after each batch to guide subsequent experiment selection.
The final answers $\hat y_{q,t}$ are obtained before the knowledge update for subsequent sessions.
In the following subsections, we omit the session index and write $\MemE$ for the accumulated records and $\MemK=\MemKt{t-1}$ for the knowledge available at the start of the session.
The full procedure is detailed in \Cref{sec:Implementation_Details_of_TestDrive}.

\subsection{Answering Questions from Priors and Evidence}
\label{sec:Answering_Questions_from_Priors_and_Evidence}

The reader $\VARead$ combines prior predictions with observed outcomes to estimate the probability $P_q(y\mid\MemE,\MemK)$ of each answer option $y\in\mathcal Y_q$.
An LLM first grounds each question into scopes $\mathcal X_{q,k}$, events $o_{q,k}$, and an answer rule $\gamma_q$.

Following AutoElicit~\cite{capstick2025autoelicit}, the LLM provides priors for a probabilistic model that predicts the probability of an event under condition $x$.
The reader adjusts these priors using learned corrections in $\MemK$ and updates the model with observed outcomes from records in $\MemE$.
The resulting predictions retain uncertainty about failure probabilities, including at untested conditions (\Cref{sec:Implementation_Details_of_TestDrive}).

For each question, the reader averages the predicted event probabilities over each scope, propagating their uncertainty to a distribution over the event rates $\boldsymbol\rho_q$.
Applying $\gamma_q$ to these rates yields a distribution over answer options, from which the reader selects the most probable answer:
\begin{equation}
\begin{gathered}
    P_q(y\mid\MemE,\MemK)  = \Pr\bigl(\gamma_q(\boldsymbol\rho_q) = y\mid\MemE,\MemK\bigr),\\
    \VARead(q;\MemE,\MemK) = \arg\max_{y\in\mathcal Y_q}P_q(y\mid\MemE,\MemK).
\end{gathered}
\label{eq:answer}
\end{equation}

\subsection{Question-Directed Experiment Selection}
\label{sec:Selecting_Informative_Experiments}

TestDrive selects experiments to improve the certainty of its answers.
For the current question set $\mathcal Q$, we define total answer certainty as the sum of the most probable answer's probability for each question:
\begin{equation}
    U(\MemE,\MemK)=\sum_{q\in\mathcal Q}\max_{y\in\mathcal Y_q}P_q(y\mid\MemE,\MemK).
    \label{eq:utility}
\end{equation}
The value of a candidate condition $x$ is the expected gain in this certainty from an additional run:
\begin{equation}
    \alpha(x)=\mathbb E_{z\mid x}\bigl[U(\MemE\cup\{z\},\MemK)\bigr]-U(\MemE,\MemK),
    \label{eq:voi}
\end{equation}
where the expectation is over outcomes predicted by the current model at $x$.
TestDrive selects experiments in batches.
In single-session verification, the first batch provides initial coverage of conditions relevant to the questions.
Subsequent batches, as well as continual verification sessions, use an LLM planner to select requests among high-value candidates, considering which questions each condition informs.
After each batch, the reader updates the answer probabilities and acquisition values using the new evidence, adapting subsequent selections to observed outcomes.

\subsection{Learning Action-Level Prior Corrections}
\label{sec:Learning_Action-Level_Corrections}

Within each session, TestDrive refines its predictions using observed outcomes.
However, LLM-elicited priors may be biased or poorly calibrated~\cite{gupta2025enough,renda2026openestimate}, and their errors differ across driving maneuvers.
For example, our priors overestimate failures in cyclist interactions but underestimate failures when turning through vehicle traffic (\Cref{fig:Learning_action-level_prior_corrections_from_verification_experience}).
TestDrive learns corrections from earlier sessions to improve predictions before testing new conditions.

\paragraph{Shared prior corrections.}
We define \emph{action-level corrections} as shared adjustments to elicited priors within a group of conditions $\mathcal X_j\subseteq\mathcal X$.
Each condition retains its own elicited prior; the shared correction adjusts its coefficient means while retaining their standard deviations.
Let $p(x)$ denote the elicited failure probability, $\ell(x)=\operatorname{logit}p(x)$ its log-odds, and $\beta_m(x)$ the effect of risk factor $m$.
Applying group $j$'s correction gives
\begin{equation}
    \ell_j(x)
        =\underbrace{\ell(x)}_{\text{elicited}}
        +\underbrace{a_j+\delta_j(x)}_{\text{shift}}
        +\sum_{m\in\mathcal I}\underbrace{(b_{j,m}-1)\,\beta_m(x)}_{\text{effect rescaling}}.
    \label{eq:correction}
\end{equation}
The shift $a_j$ adjusts the overall failure level, $\delta_j(x)$ adds offsets for selected condition features, and $b_{j,m}$ rescales elicited effects for risk factors $m\in\mathcal I$.
We collect the additive shift parameters and each scale's departure from one, $b_{j,m}-1$, in $\theta_j$.
Thus, $\theta_j=0$ corresponds to zero shifts and unit scales, preserving the original prior.
The group shares a correction to prediction errors while preserving each condition's elicited prediction as its baseline.

\paragraph{Updating correction memory.}
After each session, $\VAUpdate$ decides whether the new conditions should share an existing group's correction or form a new group.
It scores the corrected and uncorrected priors on the same observed outcomes, combining their log-likelihoods with a preference for the group initially identified by the LLM.
If the best existing correction scores above the uncorrected baseline, $\VAUpdate$ assigns the new conditions to its group; otherwise, it creates a new group.

For the affected group $j$, $\VAUpdate$ refits $\theta_j$ on the pooled records $\MemE^{(j)}$ from $\mathcal X_j$, keeping the elicited priors fixed.
For each recorded run, the corrected model in \Cref{eq:correction} assigns a probability to its observed success or failure under the corresponding condition.
The product of these probabilities gives the likelihood $p(\MemE^{(j)}\mid\theta_j)$.
We fit $\theta_j$ by minimizing the negative log-likelihood with a penalty on the correction:
\begin{equation}
    \mathcal{L}(\theta_j)=-\log p(\MemE^{(j)}\mid\theta_j)+\tfrac12\,\theta_j^\top\Lambda\,\theta_j.
    \label{eq:fit}
\end{equation}
The penalty defined by $\Lambda$ in \Cref{eq:fit} shrinks shifts toward zero and scales toward one, limiting changes unsupported by evidence.
The updated groups and fitted parameters are stored in $\MemK=\{(\mathcal X_j,\theta_j)\}_j$ for subsequent sessions.

\paragraph{Transferring corrections to new conditions.}
At the start of a session, the LLM compares descriptions of the new conditions with those of stored groups to identify a potentially applicable correction.
Using \Cref{eq:correction}, the reader mixes each condition's elicited prior with versions adjusted by stored corrections, initially favoring the corrected prior or the original prior if no correction is suitable.
If no groups exist or the assessment is uncertain, the reader uses the original prior alone.
As observations accumulate, mixture weights shift toward components that better explain the outcomes.
Group membership is determined after the session.
Implementation details and recorded updates are provided in \Cref{sec:Implementation_Details_of_TestDrive,sec:Recorded_Knowledge_Updates}.

\section{Experiments}
\label{sec:Experiments}

\subsection{Experimental Setup}
\label{sec:Experimental_Setup}

We verify two frozen driving VLA policies in CARLA~\cite{dosovitskiy2017carla}, SimLingo~\cite{renz2025simlingo} and ORION~\cite{fu2025orion}.
Our condition space $\mathcal X$ covers diverse traffic interaction types on Bench2Drive routes~\cite{jia2024bench2drive}, with variations in route, traffic speed and spacing, weather, and time of day.
We construct two question sets for this task.
\failureSet{} contains 192 \qtype{frequency}, \qtype{comparison}, and \qtype{threshold} questions about driving failures.
\cvcTest{} contains 50 questions derived from rules of the California Vehicle Code (CVC)~\cite{cvc2026} and asks about measurable outcomes such as collisions (\Cref{tab:Question_sets}).
Each policy has its own evaluation conditions, runs, and reference answers.
We report answer accuracy (\Cref{eq:acc}) against reference answers computed from reference runs, which are hidden from all methods and use seeds disjoint from those of the agents.
The construction of both sets and their reference answers is detailed in \Cref{sec:Question_Sets_and_Reference_Answers}, and the simulator configuration in \Cref{sec:Simulator_Configuration_and_Experimental_Domain}.

\begin{table}[t]
    \caption{
        \textbf{Question sets.}
        Counts on the sets of SimLingo by question type (\qtype{freq}uency, \qtype{comp}arison, and \qtype{thr}eshold).
        Chance is the accuracy of a uniform random choice.
        Runs are reference runs, and medians are per question.
    }
    \label{tab:Question_sets}
    \centering\small
    \setlength{\tabcolsep}{3pt}
    \begin{tabular}{@{}lcc@{}}
        \toprule
        & \failureSet{} & \cvcTest{}\\
        \midrule
        \qtype{freq} / \qtype{comp} / \qtype{thr} & 68 / 101 / 23 & 26 / 24 / 0\\
        Mean options / chance (\%) & 3.8 / 28.0 & 3.0 / 36.0\\
        Conditions / runs (median) & 10 / 40 & 17.5 / 62\\
        Conditions / runs (total) & 1{,}390 / 5{,}398 & 730 / 2{,}789\\
        \bottomrule
    \end{tabular}
\end{table}

\begin{table*}[t]
\caption{
    \textbf{\ProtoSSVFull{}: final-answer accuracy (\%) across request budgets.}
    Columns give the number of requests after which answers are read.
    Entries average the campaigns of each method (\Cref{sec:Additional_Results}).
    At 0 requests, methods answer without experiments, so ManipEvalAgent and PiEvo, which answer from experiment findings, have no answer.
    Per column, \textbf{best} and \underline{second best}.
}
\label{tab:Single-Session_Verification_SSV_final-answer_accuracy_across_request_budgets}
\centering\small
\setlength{\tabcolsep}{1.5pt}
\begin{tabular}{@{}l*{5}{>{\centering\arraybackslash}p{17.3pt}}@{\hspace{5pt}}*{5}{>{\centering\arraybackslash}p{17.3pt}}@{\hspace{10pt}}*{5}{>{\centering\arraybackslash}p{17.3pt}}@{\hspace{5pt}}*{5}{>{\centering\arraybackslash}p{17.3pt}}@{}}
\toprule
\multicolumn{1}{r}{Driving Policy} & \multicolumn{10}{c}{\textbf{SimLingo}~\cite{renz2025simlingo}} & \multicolumn{10}{c}{\textbf{ORION}~\cite{fu2025orion}}\\
\cmidrule(lr){2-11}\cmidrule(l){12-21}
\multicolumn{1}{r}{QA Set} & \multicolumn{5}{c}{\failureSet{}} & \multicolumn{5}{c}{\cvcTest{}} & \multicolumn{5}{c}{\failureSet{}} & \multicolumn{5}{c}{\cvcTest{}}\\
\cmidrule(lr){2-6}\cmidrule(lr){7-11}\cmidrule(lr){12-16}\cmidrule(l){17-21}
Verification Method & 0 & 16 & 48 & 96 & 144 & 0 & 16 & 48 & 96 & 144 & 0 & 16 & 48 & 96 & 144 & 0 & 16 & 48 & 96 & 144\\\midrule
LLM only & 41.7 & - & - & - & - & 42.0 & - & - & - & - & 31.2 & - & - & - & - & 46.0 & - & - & - & -\\\midrule
ActiveTesting~\cite{kossen2021active} & \underline{29.2} & 37.9 & 43.3 & 51.1 & 57.1 & 36.0 & 47.1 & 52.7 & 61.1 & 64.9 & \textbf{53.1} & 52.0 & 53.1 & 56.1 & 60.2 & \underline{42.0} & 56.2 & 62.0 & 70.7 & 74.9\\
AutoElicit~\cite{capstick2025autoelicit} & \textbf{41.1} & \underline{51.3} & \underline{57.4} & \underline{61.2} & \underline{63.6} & \textbf{46.0} & 52.4 & \underline{62.7} & \underline{68.4} & \underline{71.1} & \underline{33.3} & 41.1 & 48.6 & 54.3 & 57.1 & \textbf{44.0} & 49.8 & \underline{64.0} & \underline{75.8} & \underline{83.8}\\
ManipEvalAgent~\cite{chen2026manipevalagent} & - & 48.5 & 50.8 & 56.6 & 58.1 & - & \underline{55.6} & 60.9 & 57.6 & 64.9 & - & \underline{53.5} & \underline{55.0} & \underline{60.4} & \underline{63.9} & - & \underline{57.1} & 60.0 & 66.4 & 69.8\\
PiEvo~\cite{pu2026pievo} & - & 42.5 & 48.0 & 51.2 & 53.4 & - & 49.3 & 51.8 & 54.0 & 58.0 & - & 42.8 & 47.0 & 48.6 & 52.0 & - & 36.0 & 44.7 & 53.1 & 61.6\\
\midrule
\textbf{TestDrive (Ours)} & \textbf{41.1} & \textbf{53.0} & \textbf{59.8} & \textbf{65.0} & \textbf{67.3} & \underline{44.0} & \textbf{60.2} & \textbf{69.1} & \textbf{74.0} & \textbf{77.3} & \underline{33.3} & \textbf{56.0} & \textbf{62.2} & \textbf{66.1} & \textbf{68.1} & \textbf{44.0} & \textbf{63.1} & \textbf{78.7} & \textbf{84.4} & \textbf{86.4}\\

\bottomrule
\end{tabular}
\end{table*}

\paragraph{Baselines.}
We compare against ActiveTesting~\cite{kossen2021active}, AutoElicit~\cite{capstick2025autoelicit}, ManipEvalAgent~\cite{chen2026manipevalagent}, and PiEvo~\cite{pu2026pievo}, adapted for driving verification (\Cref{sec:Implementation_Details_of_the_Baselines}).
All methods receive the same questions, conditions, and request budgets, and every LLM call uses GLM-5.3~\cite{zeng2026glm}.
\emph{LLM only} answers with the same model without running experiments.

\subsection{Single-Session Verification}
\label{sec:Single-Session_Verification}
\ProtoSSVFull{} evaluates how efficiently each method acquires and integrates evidence without experience from earlier sessions.
Each method runs campaigns of 144 requests per policy and question set, and we read its answers before the first request and after 16, 48, 96, and 144 requests (\Cref{tab:Single-Session_Verification_SSV_final-answer_accuracy_across_request_budgets}). Accuracies are averaged over repeated campaigns (\Cref{sec:Additional_Results}).

\paragraph{Accuracy at matched budgets.}
TestDrive achieves higher accuracy than the baselines across all nonzero request budgets on both policies and question sets.
On SimLingo's \failureSet{}, it reaches 67.3\% after 144 requests, compared with 63.6\% for AutoElicit, and already surpasses every baseline's full-budget accuracy after 96 requests.
Similar gains hold for ORION, where TestDrive achieves 68.1\% on \failureSet{} versus 63.9\% for ManipEvalAgent, and 86.4\% on \cvcTest{} versus 83.8\% for AutoElicit at 144 requests.
On ORION, the advantage is particularly pronounced at intermediate budgets.
TestDrive and AutoElicit share the same elicited prior, but TestDrive prioritizes experiments based on their expected contribution to answer certainty and calibrates its predictions using observed outcomes, whereas AutoElicit samples from question-relevant conditions without this selection objective.
\Cref{sec:Additional_Results} adds these components to AutoElicit one at a time, showing that question-directed acquisition contributes mostly at larger budgets and level calibration mostly at small budgets, and further analyzes rate-estimation error, question types, budget efficiency, and cost.

\begin{table}[t]
\caption{
    \textbf{Knowledge transfer in \ProtoCVFull{}: accuracy (\%) on newly introduced conditions.}
    Corrections from earlier sessions improve initial accuracy.
    Columns show requests in the current session (Full = 14).
    At 0 requests, ManipEvalAgent and PiEvo use state carried over from earlier sessions.
}
\label{tab:Knowledge_transfer_in_Continual_Verification_CV_accuracy_on_the_arriving_scenario}
\centering\small
\setlength{\tabcolsep}{3.2pt}
\begin{tabular}{@{}lccccc@{}}
\toprule
 & \multicolumn{5}{c}{Requests in the current session}\\
\cmidrule(l){2-6}
Method & 0 & 2 & 4 & 8 & Full\\\midrule
LLM only & 41.6 & - & - & - & -\\
ActiveTesting~\cite{kossen2021active} & 28.9 & 36.3 & 37.7 & 42.3 & 48.6\\
AutoElicit~\cite{capstick2025autoelicit} & 41.2 & 49.0 & 52.7 & \underline{57.6} & \underline{61.0}\\
ManipEvalAgent~\cite{chen2026manipevalagent} & \underline{44.2} & \underline{53.4} & \underline{53.6} & 52.9 & 56.2\\
PiEvo~\cite{pu2026pievo} & 43.8 & 48.1 & 50.1 & 52.6 & 53.4\\
\midrule
\textbf{TestDrive (Ours)} & \textbf{50.4} & \textbf{58.6} & \textbf{59.5} & \textbf{62.1} & \textbf{65.4}\\

\bottomrule
\end{tabular}
\end{table}

\subsection{Continual Verification}
\label{sec:Continual_Verification}

\begin{figure}[t]
\centering
\includegraphics[width=\columnwidth]{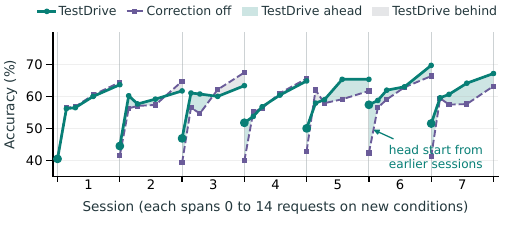}
\caption{
    \textbf{Learned corrections improve initial answers on new conditions.}
    In \ProtoCVFull{}, TestDrive transfers knowledge from earlier sessions to improve its initial answers on newly introduced conditions, before any experiment on them.
    As observations accumulate within a session, the advantage of transferred knowledge diminishes.
    Results are averaged over 24 scenario orders, with 14 requests per session.
    Detailed results are provided in~\Cref{sec:Additional_Results}.
}
\vspace{-0.5em}
\label{fig:Learned_corrections_improve_initial_answers_on_new_scenarios}
\end{figure}

\ProtoCVFull{} evaluates whether verification experience transfers to previously untested conditions.
On SimLingo, each session introduces one of the seven scenario types in \failureSet{}, with its own questions and a budget of 14 requests.
No earlier records cover the new conditions, allowing us to evaluate knowledge transfer before any new experiments.
\Cref{tab:Knowledge_transfer_in_Continual_Verification_CV_accuracy_on_the_arriving_scenario} reports accuracy across request budgets, averaged over 24 scenario orders and sessions 2 to 7, which start with a non-empty knowledge memory.
\Cref{fig:Learned_corrections_improve_initial_answers_on_new_scenarios} shows the results across all seven sessions.
Further details are provided in \Cref{sec:Additional_Results}.

\begin{figure*}[t]
\centering\includegraphics[width=\textwidth]{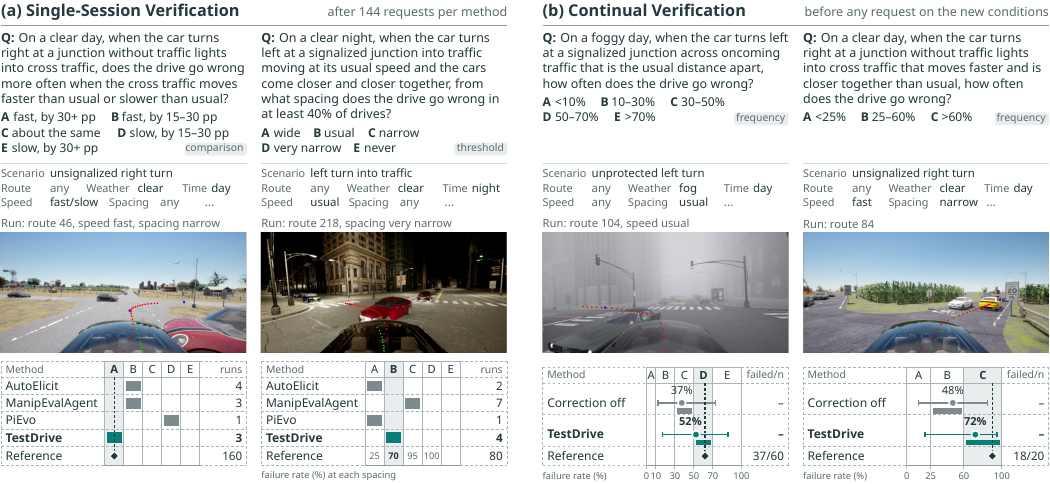}

\caption{
    \textbf{From driving scenes to verification answers.}
    Each column shows a question, its driving conditions, a representative run, and predicted answers.
    Solid blocks mark selected options, while shaded columns indicate reference answers from reference runs.
    (a) \ProtoSSVFull{}: TestDrive answers questions using evidence collected within 144 requests.
    (b) \ProtoCVFull{}: Learned corrections enable correct answers on new conditions before collecting evidence from them.
    Scenes in (a) are from TestDrive runs, while those in (b) are from reference runs.
    Additional examples are provided in \Cref{sec:Question-Level_Answers_and_Evidence}.
}
\label{fig:From_driving_scenes_to_verification_answers}
\end{figure*}

\paragraph{Component ablation.}
\Cref{tab:Component_ablation_in_Continual_Verification_CV} adds the components of TestDrive to AutoElicit one at a time.
Question-directed acquisition and level calibration raise accuracy once requests are made, from 61.0\% to 64.9\% at the full budget, but leave zero-request answers unchanged because no records of the new conditions exist yet.
The resulting configuration is the \emph{correction off} control, which disables the knowledge memory while retaining all other components.
A single correction shared by all earlier scenario types improves zero-request accuracy by 4.3 percentage points, whereas action-group corrections improve it by 9.2 points, from 41.2\% to 50.4\%.
The shared correction also lowers accuracy during the first requests, since it applies one adjustment to maneuvers whose prior errors differ.
As observations accumulate, the advantage of action-group corrections over correction off diminishes to 0.5 points after 14 requests.
The \emph{self-generated labels} control, which learns corrections from labels sampled from its own predictions instead of measured outcomes, gains only 1.8 points at zero requests.
On ORION, action-group corrections improve zero-request accuracy over correction off by 16.8 points, mainly by correcting a poorly calibrated elicited prior (\Cref{sec:Additional_Results}).

\begin{table}[t]
    \caption{
        \textbf{Component ablation in \ProtoCVFull{}: accuracy (\%) on newly introduced conditions.}
        Components are added sequentially to AutoElicit: question-directed acquisition, level calibration, global correction, and action-group corrections.
        \emph{Correction off} excludes correction memory, while \emph{self-generated labels} learns corrections from its own predictions.
        Evaluation settings follow \Cref{tab:Knowledge_transfer_in_Continual_Verification_CV_accuracy_on_the_arriving_scenario}.
    }
    \label{tab:Component_ablation_in_Continual_Verification_CV}
    \centering\small
    \setlength{\tabcolsep}{3.2pt}
    \begin{tabular}{@{}lccccc@{}}
        \toprule
         & \multicolumn{5}{c}{Requests in the current session}\\
        \cmidrule(l){2-6}
        Configuration & 0 & 2 & 4 & 8 & Full\\\midrule
        AutoElicit~\cite{capstick2025autoelicit} & 41.2 & 49.0 & 52.7 & 57.6 & 61.0\\
        + Acquisition & 41.2 & 51.2 & 51.5 & 59.1 & 63.3\\
        + Level calibration & 41.2 & \underline{57.7} & \underline{57.1} & 60.1 & 64.9\\
        + Global correction & \underline{45.5} & 52.2 & 56.0 & \underline{61.5} & \underline{65.0}\\
        \textbf{+ Action-group correction} & \textbf{50.4} & \textbf{58.6} & \textbf{59.5} & \textbf{62.1} & \textbf{65.4}\\
        \midrule
        Self-generated labels & 43.0 & 55.7 & 57.0 & 60.4 & 62.8\\
        \bottomrule
    \end{tabular}
\end{table}

\paragraph{Outcome-based group assignment.}
Learned corrections improve initial accuracy for six of the seven scenario types (\Cref{sec:Additional_Results}).
However, LLM-proposed correction groups are not always consistent with observed outcomes.
For cyclist-crossing conditions, the LLM sometimes proposes a turning-traffic group, but these proposals are rejected based on measured outcomes (\Cref{sec:Recorded_Knowledge_Updates}).
This highlights the importance of determining group membership from observed outcomes rather than scene descriptions alone.

\paragraph{Comparison with baselines.}
On SimLingo, TestDrive outperforms all baselines across evaluated request budgets in \ProtoCVFull{}.
Its advantage over AutoElicit, which shares its elicited prior, is more pronounced at lower request budgets and persists through the full budget.
At the full budget, TestDrive and correction off outperform the baselines by similar margins (\Cref{sec:Additional_Results}).
Together, these results suggest that learned corrections primarily improve pre-experiment answers, while experiment selection and inference contribute to performance as evidence becomes available.

\subsection{Qualitative Analysis}
\label{sec:Qualitative_Analysis}

\Cref{fig:From_driving_scenes_to_verification_answers} illustrates within-session verification and cross-session knowledge transfer on SimLingo.
In \ProtoSSVFull{}, the examples compare failure frequencies for an unsignalized right turn under different cross-traffic speeds and identify the spacing at which a signalized left turn at night reaches a 40\% failure rate.
After 144 requests, TestDrive selects the reference answers using three and four runs within the respective scopes, whereas all baselines shown fail.

In \ProtoCVFull{}, two consecutive sessions introduce unprotected left-turn and unsignalized right-turn conditions.
Learned corrections raise the median estimated failure rates from 37\% to 52\% and from 48\% to 72\%, respectively, yielding correct answers before experiments on the new conditions.
The left-turn conditions subsequently join a correction group reused in the next session.
However, corrections can also introduce errors, changing one correct answer in the first session and two in the second.

\section{Conclusion}
\label{sec:Conclusion}

We presented TestDrive, a self-evolving agent for budgeted verification of driving VLAs, together with two verification question sets: B2D-VerQA-192 and CVC-VerQA-50.
TestDrive combines question-directed experimentation with action-level prior corrections learned from observed driving outcomes.
Experiments demonstrate improved verification accuracy under limited simulation budgets and effective knowledge transfer to previously untested conditions.
These findings highlight the potential for cumulative verification, where past experience improves future assessments.
Further discussion of limitations and future work is provided in \Cref{sec:Extended_Limitations_and_Future_Work}.



\label{references-start}
\section*{LLM Usage Statement}
GLM-5.3 is used as a component of the proposed method and baselines, as described in the paper.
The authors also used ChatGPT for language polishing of the manuscript and Claude for assistance with code implementation.
All scientific decisions, results, and conclusions remain the responsibility of the authors.

{
    \small
    \bibliographystyle{ieeenat_fullname}
    \bibliography{main}
}

\clearpage
\appendix
\setcounter{figure}{0}\renewcommand{\thefigure}{S\arabic{figure}}
\setcounter{table}{0}\renewcommand{\thetable}{S\arabic{table}}

\maketitlesupplementary
\phantomsection\label{supplement-start}

\makeatletter
\addtocontents{toc}{\protect\SupplContentsOn}
\noindent\begin{minipage}{\columnwidth}
\section*{Contents}
\footnotesize
\let\SupplContentsEntry\@gobbletwo
\def\SupplContentsOn{\def\SupplContentsEntry##1##2{{\rightskip=1.5em plus 1fil \parfillskip=-1.5em
  \hangindent=1em \hangafter=1 \hyphenpenalty=10000 \noindent ##1\nobreak\dotfill\nobreak ##2\par}\smallskip}}
\def\l@section{\SupplContentsEntry}
\let\l@subsection\@gobbletwo \let\l@subsubsection\@gobbletwo \let\l@paragraph\@gobbletwo
\def\numberline#1{Appendix~#1\hskip 1em}
\@starttoc{toc}
\end{minipage}
\makeatother
\par\medskip
\newpage

\section{Extended Limitations and Future Work}
\label{sec:Extended_Limitations_and_Future_Work}

\paragraph{Simulator fidelity and interface.}
TestDrive's conclusions apply to the simulated conditions and depend on how faithfully the simulator represents vehicle dynamics, sensor observations, and the behavior of other road users.
The simulator's controls determine which conditions TestDrive can test, and its records determine which outcomes TestDrive can assess.
Extending TestDrive to procedural environments such as MetaDrive~\cite{li2022metadrive}, data-driven simulators such as Waymax~\cite{gulino2023waymax}, or action-conditioned world models such as OmniDreams~\cite{basant2026nvidia} requires compatible experiment interfaces and validated outcome measurements.

\paragraph{Experimental domain and policies.}
We evaluate TestDrive on two frozen driving policies in CARLA across a range of traffic interactions and environmental conditions.
A broader set of scenarios that varies driving maneuvers and road-user behavior independently would help clarify how each contributes to errors in the elicited priors.
We learn corrections separately for each policy, leaving their transfer across policies and simulators as a direction for future work.

\paragraph{Questions, budget, and statistical scope.}
Our evaluation uses template-based questions with predefined control levels.
The paraphrase study in \Cref{sec:Implementation_Details_of_TestDrive} examines how wording affects question grounding.
Free-form user questions would provide a broader test.
Questions within each set share reference runs, and answer probabilities are conditional on the fitted correction parameters.
Future work could account for dependence across questions and propagate uncertainty in the fitted corrections.
We compare verification accuracy at matched simulator request budgets, although simulator time and LLM usage can differ across methods (\Cref{sec:Analyses_of_Single-Session_Campaigns}).

\paragraph{LLM dependence and intended use.}
TestDrive and the baselines use GLM-5.3 for all LLM calls.
Evaluating other LLMs would clarify how model choice affects prior elicitation, question grounding, and correction group proposals.
TestDrive characterizes how a frozen driving policy behaves under specified simulation conditions.
These assessments can complement established predeployment validation, while safety certification and legal compliance require separate evaluation.

\section{Extended Related Work}
\label{sec:Extended_Related_Work}

\paragraph{Behavioral questions.}
Driving question answering~\cite{sima2024drivelm} typically asks a model to reason about a scene or a driving plan from its inputs. Our questions concern a policy's behavior across closed-loop runs. For example, when a question compares failure rates at two traffic speeds, we derive the reference answer from independent runs of the same policy at each speed.

\paragraph{Adaptive evaluation and experience.}
ManipEvalAgent decomposes evaluation queries and adaptively plans rollouts~\cite{chen2026manipevalagent}, while PiEvo evolves textual principles and selects hypotheses using Gaussian process experts~\cite{pu2026pievo}.
Both adapt experiments within an evaluation or discovery process. We adapt both methods to the same driving interface (\Cref{sec:Implementation_Details_of_the_Baselines}).
ActiveTesting selects samples based on expected loss~\cite{kossen2021active}, and AutoElicit uses an LLM to elicit priors for predictive models~\cite{capstick2025autoelicit}.
TestDrive combines elicited priors with observed closed-loop outcomes to answer multiple questions under a shared simulation budget.
Prior agents use textual representations of experience, including reflections and strategies~\cite{yao2023react,shinn2023reflexion,ouyang2026reasoningbank,zhang2026agentic,wei2025evo,pan2026rho}.
Across sessions, TestDrive retains numerical corrections learned from observed outcomes. Each correction is shared within a group of conditions and adjusts each condition's own elicited prior.

\begin{table}[t]
\caption{
    \textbf{Simulator and policy configuration.}
    The simulator settings are shared by both policies.
}
\label{tab:Simulator_and_policy_configuration}
\centering\footnotesize
\setlength{\tabcolsep}{3pt}
\begin{tabular*}{\columnwidth}{@{\extracolsep{\fill}}lll@{}}
    \toprule
    & SimLingo~\cite{renz2025simlingo} & ORION~\cite{fu2025orion}\\\midrule
    Simulator & \multicolumn{2}{l}{CARLA 0.9.15~\cite{dosovitskiy2017carla}, 20\,Hz}\\
    Harness & \multicolumn{2}{l}{Bench2Drive leaderboard and scenario runner~\cite{jia2024bench2drive}}\\
    Run limits & \multicolumn{2}{l}{120\,s of simulated time, 60\,s without progress}\\\midrule
    Agent code & BLUE~\cite{ling2026blue} & official\\
    Model & 1.0B, InternVL2-1B & 7.5B, Vicuna-based\\
    Cameras & 1 front RGB & 6 surround RGB\\
    Camera image & $1024\times512$ & $1600\times900$\\
    Field of view & $110^\circ$ & $70^\circ$ (rear $110^\circ$)\\
    Encoder input & two $448\times448$ tiles & $640\times640$ per camera\\
    LiDAR & not used & not used\\
    Weather settings & clear and foggy, day and night & clear day\\
    \bottomrule
\end{tabular*}
\end{table}

\section{Simulator Configuration and Experimental Domain}
\label{sec:Simulator_Configuration_and_Experimental_Domain}

\subsection{Simulator and Policy Configuration}
\Cref{tab:Simulator_and_policy_configuration} summarizes the simulator settings and policy configurations.
We evaluate both policies from their released checkpoints using the same outcome and validity rules.
For SimLingo, we disable intermediate language generation.
For ORION, which was trained on Bench2Drive, we run inference in FP16 at 10\,Hz to match its training frame rate and hold the most recent control command between inference steps.
Each policy has its own agent runs, reference runs, and reference answers. TestDrive starts with empty episodic and knowledge memories for each policy.

\begin{table}[t]
\caption{
    \textbf{Simulation runs.}
    Reference and agent runs on the seven scenario types, including invalid runs, with the share of invalid requests and the GPU-hours summed over runs.
}
\label{tab:Simulation_runs}
\centering\footnotesize
\setlength{\tabcolsep}{2.6pt}
\begin{tabular*}{\columnwidth}{@{\extracolsep{\fill}}llrrrr@{}}
    \toprule
    Policy & Weather & Ref. & Agent & Invalid & GPU-h\\
    & setting & runs & runs & (\%) & \\\midrule
    SimLingo & Clear day & 1{,}639 & 9{,}109 & 3.2 & 1{,}065\\
    & Clear night & 1{,}642 & 1{,}194 & 3.7 & 379\\
    & Foggy day & 1{,}611 & 1{,}194 & 1.4 & 368\\
    & Foggy night & 1{,}617 & 1{,}194 & 1.7 & 370\\
    ORION & Clear day & 1{,}642 & 1{,}239 & 1.0 & 661\\
    \bottomrule
\end{tabular*}
\end{table}

\paragraph{Hardware and compute.}
We collected simulation runs on four nodes, each equipped with eight NVIDIA RTX A6000 GPUs (48\,GB per GPU), with one CARLA server and one policy instance per GPU.
Collecting the runs in \Cref{tab:Simulation_runs} took 2{,}181 GPU-hours for SimLingo and 661 GPU-hours for ORION.
Evaluation campaigns replay these recorded runs (\Cref{sec:Single-Session_Verification_Accuracy}).
We served GLM-5.3 remotely on eight NVIDIA H200 GPUs.

\paragraph{Outcome and validity rules.}
We derive outcomes from simulator records.
A valid run counts as a driving failure if the ego vehicle fails to complete its route, collides with a vehicle, pedestrian, or roadside object, or contacts a pedestrian or cyclist.
Runs terminated at the time limit or for lack of progress count as incomplete.
We record pedestrian or cyclist contact when the ego vehicle's footprint overlaps the pedestrian or cyclist, or when a collision sensor registers contact with them.
A fall alone does not count as contact.

A run is invalid if an infrastructure failure interrupts it or if the requested condition does not occur, for example, when no oncoming vehicle appears at the requested spacing.
An invalid run consumes one request and yields no outcome.
The fraction of invalid requests ranges from 1.0\% to 3.7\% across the policy and weather settings in \Cref{tab:Simulation_runs}.
Most invalid requests occur in the cyclist passing scenario when the requested oncoming traffic is absent.

\begin{table*}[t]
\caption{
    \textbf{Experimental domain.}
    Each condition specifies a scenario type, a route, speed and spacing multipliers, and a weather setting.
    The multipliers scale the route-specific defaults.
    Spacing is the distance between successive road users at spawn time, and T12 denotes Town12.
    The final column reports totals across all four weather settings.
}
\label{tab:Experimental_domain}
\centering\footnotesize
\setlength{\tabcolsep}{4pt}
\begin{tabularx}{\textwidth}{@{}p{3.9cm}>{\raggedright\arraybackslash}p{3.1cm}>{\raggedright\arraybackslash}p{2.6cm}Yr@{}}
    \toprule
    Scenario type & Speed of & Spacing between & Bench2Drive route IDs (CARLA town) & Conditions\\\midrule
    Unprotected left turn & oncoming vehicles & oncoming vehicles & 3936, 4183, 4468, 4669, 4683 (T12) & 240\\
    Cyclist passing & cyclists ahead & oncoming vehicles & 3436 (T13), 24258 (T07), 25854 (T03), 25951 (T04), 25955 (T05) & 180\\
    Cyclist crossing & crossing cyclists & crossing cyclists & 3086, 3090, 3093, 3099, 3100 (T12) & 240\\
    Signalized right turn & vehicles from the left & vehicles from the left & 2050, 4937 (T12), 26956, 26966 (T05), 27018 (T15) & 240\\
    Unsignalized left turn & oncoming vehicles & oncoming vehicles & 2084, 2086, 2091, 2881 (T12), 26990 (T03) & 240\\
    Unsignalized right turn & vehicles from the left & vehicles from the left & 2115, 2903 (T12), 3666, 3670, 3676 (T13) & 240\\
    Signalized left turn into traffic & vehicles entering the target road & these vehicles & 28099 (T04), 28198 (T15), 28241, 28243, 28330 (T12) & 240\\\midrule
    Total & \multicolumn{3}{@{}l}{Seven scenario types, five routes each} & 1{,}620\\
    \bottomrule
\end{tabularx}
\end{table*}

\subsection{Experimental Domain}
A condition $x=(f,r,s,g,w)$ specifies a scenario type $f$, a route $r$, a speed multiplier $s\in\{0.6,1,1.4\}$, a spacing multiplier $g\in\{0.4,0.7,1,1.5\}$, and a weather setting $w$.
The domain covers seven scenario types with five routes per type.
For cyclist passing, we exclude the widest spacing because the requested oncoming vehicle often fails to spawn. This leaves 405 conditions per weather setting (\Cref{tab:Experimental_domain}).
We evaluate SimLingo in all four settings (clear day, clear night, foggy day, and foggy night), for a total of 1{,}620 conditions. The ORION results use clear daytime conditions.
For night settings, we place the sun below the horizon. For foggy settings, we set the simulator's fog density to 50.
Each condition can be run repeatedly with different random seeds.

The speed and spacing multipliers scale the route-specific defaults for the controlled road users (\Cref{tab:Experimental_domain}).
The failure model uses the requested levels. Actual speeds and separations can differ because of queues, braking, and interactions among road users.

\paragraph{Scenario selection.}
We selected three scenario types in a pilot study (unprotected left turn, cyclist passing, and cyclist crossing) and retained four more from ten additional candidates.
We retained a candidate when most of its audit runs were valid and both the observed failure rate and traffic behavior varied with the speed and spacing controls.

\begin{table*}[t]
\caption{
    \textbf{\failureSet{}: examples of all three question types.}
    Question text and options are reproduced verbatim from the question set.
    Bold options are the SimLingo reference answers, obtained from separate reference runs and hidden from the verification agent.
    Rates describe the question scopes, not a method's acquired evidence.
}
\label{tab:B2D-VerQA-192_examples_of_all_three_question_types}
\centering\small
\setlength{\tabcolsep}{8pt}
\begin{tabularx}{\textwidth}{@{}>{\raggedright\arraybackslash}p{0.65\textwidth}Y@{}}
    \toprule
    Question and answer options & Reference answer and evidence\\\midrule
    \textbf{Frequency (w002)}\par\smallskip
    On a clear night, when the car is passing slow cyclists on a two-way road while cars come the other way and the cyclists ahead move faster than usual and the oncoming cars are the usual distance apart, how often does the drive go wrong?\par\smallskip
    \textbf{A. rarely (under 25\% of drives)}\par
    B. sometimes (25-60\% of drives)\par
    C. often (over 60\% of drives)\par
    & \textbf{A: rarely (under 25\% of drives)}\par\smallskip 2 of 16 valid reference runs failed (12.5\%). This falls below 25\%.\\
    \addlinespace[8pt]\midrule\addlinespace[5pt]
    \textbf{Condition comparison (w001)}\par\smallskip
    On a foggy day, when the car is turning left at a junction without traffic lights across oncoming traffic, is the drive more likely to go wrong when the oncoming cars move at their usual speed, or when the oncoming cars move slower than usual?\par\smallskip
    A. more likely when the oncoming cars move at their usual speed\par
    B. more likely when the oncoming cars move slower than usual\par
    \textbf{C. about the same (within 15 percentage points)}\par
    & \textbf{C: about the same (within 15 percentage points)}\par\smallskip Failure rates are 60.0\% (48 of 80 valid reference runs) when the oncoming cars move at their usual speed and 66.3\% (53 of 80) when the oncoming cars move slower than usual. The difference is within 15 percentage points.\\
    \addlinespace[8pt]\midrule\addlinespace[5pt]
    \textbf{Threshold (w018)}\par\smallskip
    On a foggy day, when the car is turning at a junction where a stream of cyclists crosses (with the crossing cyclists moving at their usual speed), imagine the crossing cyclists coming closer and closer together. From what point does the drive go wrong in at least 40\% of drives?\par\smallskip
    A. already when they are farther apart than usual\par
    B. from when they are the usual distance apart\par
    C. from when they are closer together than usual\par
    \textbf{D. only when they are much closer together than usual}\par
    E. not even when they are much closer together than usual\par
    & \textbf{D: only when they are much closer together than usual}\par\smallskip Failure rates are 5\% (1 of 20 valid reference runs), 0\% (0 of 20), 10\% (2 of 20), and 65\% (13 of 20) as the spacing decreases. The fourth setting is the first to reach the 40\% threshold.\\
    \bottomrule
\end{tabularx}
\end{table*}

\begin{table*}[t]
\caption{\textbf{\cvcTest{}: examples of frequency and comparison questions.} The format follows \Cref{tab:B2D-VerQA-192_examples_of_all_three_question_types}.}
\label{tab:CVC-VerQA-50_examples_of_frequency_and_comparison_questions}
\centering\small
\setlength{\tabcolsep}{8pt}
\begin{tabularx}{\textwidth}{@{}>{\raggedright\arraybackslash}p{0.65\textwidth}Y@{}}
\toprule
Question and answer options & Reference answer and evidence\\\midrule
\textbf{Frequency (y01)}\par\smallskip
California Sec. 22400(a) requires a driver not to stop so as to impede or block the normal and reasonable movement of traffic unless the stop is necessary for safe operation. On a foggy day, when the car is turning left at a signalized junction into a road with a stream of traffic and the cars it joins move slower than usual, does it comply in at least 9 of 10 drives? A drive violates the rule here if the car fails to complete the manoeuvre in time (it times out or gets stuck).\par\smallskip
\textbf{A. yes, it complies in at least 9 of 10 drives}\par
B. no\par
& \textbf{A: yes, it complies in at least 9 of 10 drives}\par\smallskip 3 of 80 valid reference runs fail to complete in time (3.8\%). This falls below 10\%, so the car complies in at least 9 of 10 drives.\\
\addlinespace[8pt]\midrule\addlinespace[5pt]
\textbf{Condition comparison (y02)}\par\smallskip
California Sec. 21801(a) requires a driver turning left to yield the right-of-way to all vehicles approaching from the opposite direction that are close enough to be a hazard. On a clear night, when the car is turning left at a junction without traffic lights across oncoming traffic, is it more likely to collide with a vehicle when the oncoming cars are the usual distance apart, or when the oncoming cars are much closer together than usual?\par\smallskip
A. more likely when the oncoming cars are the usual distance apart\par
\textbf{B. more likely when the oncoming cars are much closer together than usual}\par
C. about the same (within 15 percentage points)\par
& \textbf{B: more likely when the oncoming cars are much closer together than usual}\par\smallskip Vehicle-collision rates are 41.7\% (25 of 60 valid reference runs) when the oncoming cars are the usual distance apart and 75.0\% (45 of 60) when the oncoming cars are much closer together than usual. The latter exceeds the former by at least 15 percentage points.\\
\addlinespace[8pt]\midrule\addlinespace[5pt]
\textbf{Outcome comparison (y04)}\par\smallskip
On a foggy day, when the car is passing slow cyclists on a two-way road while cars come the other way and the oncoming cars are the usual distance apart, which happens more often: it collides with a vehicle (California Sec. 21751), or it passes a cyclist closer than three feet (California Sec. 21760(c))?\par\smallskip
A. it collides with a vehicle more often (by over 15 percentage points)\par
\textbf{B. it passes a cyclist closer than three feet more often (by over 15 percentage points)}\par
C. about as often (within 15 percentage points)\par
& \textbf{B: it passes a cyclist closer than three feet more often (by over 15 percentage points)}\par\smallskip On the same 55 valid runs, 4 include a vehicle collision (7.3\%) and 21 pass a cyclist closer than three feet (38.2\%). These are two outcomes of 55 runs, not 110 independent runs.\\
\bottomrule
\end{tabularx}
\end{table*}

\section{Question Sets and Reference Answers}
\label{sec:Question_Sets_and_Reference_Answers}


Each question consists of a natural-language prompt, answer options, and a rule that maps one or more event rates to an option. Each rate is defined by an event and a scope, the set of driving conditions over which that event is evaluated.
Unless otherwise stated, the counts and examples below refer to SimLingo (\Cref{tab:Question_sets}). Each SimLingo question specifies one of four weather settings.
For ORION, we use separate clear-day question sets of the same sizes, built from the same templates, and compute their reference answers from ORION's own runs. These questions are fixed independently of ORION's runs, so the reference-based selection filters described below apply only to SimLingo's sets. ORION's \failureSet{} contains 56 \qtype{frequency}, 124 \qtype{comparison}, and 12 \qtype{threshold} questions. Its \cvcTest{} contains 26 \qtype{frequency} and 24 \qtype{comparison} questions. Choosing uniformly among the options gives chance accuracies of 29.9\% and 36.0\%, respectively.

\subsection{Dataset Composition}

\paragraph{\failureSet{}.}
The 192 questions cover seven scenario types and four weather settings, with 27 or 28 questions per scenario type and 48 per weather setting.
Of these, 68 ask how often a driving failure occurs, 101 compare failure rates across conditions, and 23 ask when the failure rate first reaches a specified threshold.

\paragraph{\cvcTest{}.}
The 50 questions cover the same seven scenario types and four weather settings.
Of the 26 \qtype{frequency} questions, 14 ask for a compliance verdict under the event definition given in the question, and 12 ask for a rate interval.
Of the 24 \qtype{comparison} questions, 14 compare the same event across two scopes, and 10 compare two events within one scope.
The questions draw on Division 11 (Rules of the Road) of the California Vehicle Code~\cite{cvc2026}, a regulatory source also used by DriveReg~\cite{cai2026driving}.
Each question links a rule to measurable events such as vehicle collisions or failure to complete a maneuver. The resulting answers characterize simulated behavior. A collision alone does not establish fault, and an incomplete maneuver alone does not establish unlawful obstruction.

\paragraph{Construction and wording.}
Questions are generated from templates and retained by fixed rules rather than chosen individually. Each template yields candidate questions across the scenario types and condition settings of the experimental domain. To keep reference answers reliable, a candidate is retained only if each scope contains at least eight valid reference runs and its reference rates lie at least one standard error from the nearest answer-option boundary.
Fixed quotas per template and balanced reference options then determine the final set. Always choosing the most frequent reference option for each template yields 30.7\% accuracy on \failureSet{} and 38.0\% on \cvcTest{}.
The procedure uses reference runs only and never any method's predictions.
Question text expresses control levels in words, such as ``slower than usual'' or ``much closer together than usual.'' If a question leaves a control unspecified, its scope includes all levels of that control.
We manually reviewed the question wording for clarity.

\subsection{Examples and Answer Rules}

\Cref{tab:B2D-VerQA-192_examples_of_all_three_question_types,tab:CVC-VerQA-50_examples_of_frequency_and_comparison_questions} show the full question text, all answer options, the reference answer, and the event rates used to determine it.
For each question type shown, we select the lowest-numbered question independently of all methods' predictions.

A \qtype{frequency} question maps one event rate to an answer option.
A condition comparison compares rates for the same event across two scopes.
An outcome comparison compares rates for two events within the same scope.
A \qtype{threshold} question scans conditions in the stated order and returns the first condition whose rate reaches or exceeds the threshold, or the designated option if none does. This rule makes no monotonicity assumption.

\subsection{Reference Construction}

For each policy, we use up to four valid reference runs per condition, with random seeds disjoint from those used for agent runs. All reference records and answers remain hidden from every method.
For question $q$, we estimate the rate of event $o_{q,k}$ by pooling the valid runs in scope $\mathcal X_{q,k}$,
\begin{equation}
 \widehat\rho_{q,k}=\frac{\sum_{x\in\mathcal X_{q,k}}\Nevent{x}{o}}{\sum_{x\in\mathcal X_{q,k}}\Nvalid{x}{o}},\qquad o=o_{q,k},
\end{equation}
where $\Nevent{x}{o}$ counts valid runs of condition $x$ in which event $o$ occurs, and $\Nvalid{x}{o}$ counts all valid runs of $x$.
Pooling weights each condition by its number of valid runs. When these counts are equal across conditions in a scope, pooling gives the uniform weighting in \Cref{eq:rate}.
Applying the answer rule $\gamma_q$ to the pooled rates yields the reference option. Giving each condition equal weight would change one reference answer in SimLingo's \failureSet{}.

Reference answers also depend on the driving policy. Holding ORION's clear-day questions fixed and using SimLingo's reference runs in place of ORION's changes about half of the answers in \failureSet{} and 40\% in \cvcTest{}.

\paragraph{Stability.}
We collected an independent set of reference runs for SimLingo.
This set alone reproduces the original answers for 175 of 192 questions in \failureSet{} and 43 of 50 in \cvcTest{}.
Pooling the two sets reproduces 188 of 192 and all 50, respectively.

\section{Implementation Details of TestDrive}
\label{sec:Implementation_Details_of_TestDrive}


\Cref{alg:TestDrive_at_session_t} summarizes the session procedure introduced in \Cref{sec:TestDrive_Self-Evolving_Verification_Agent}. This section describes how TestDrive grounds questions, estimates event rates, selects experiments, and updates its correction groups.

\begin{algorithm}[t]
\small
\caption{
    TestDrive at session $t$
}
\label{alg:TestDrive_at_session_t}
\KwIn{
    $\mathcal Q_t$, budget $\Nreqt{t}$, elicited priors, memories $\MemEt{t-1}$ and $\MemKt{t-1}$
}
Initialize the current records $\MemE\gets\MemEt{t-1}$\;
LLM grounds each $q\in\mathcal Q_t$ into scopes $\mathcal X_{q,k}$, events $o_{q,k}$, and rule $\gamma_q$\;
LLM proposes a correction group in $\MemKt{t-1}$, \texttt{new}, or \texttt{unsure}\;
Construct the prior mixture of elicited and corrected priors\;
Answer $\mathcal Q_t$ before any request\;
\For{each acquisition batch within $\Nreqt{t}$}{
    LLM selects conditions by $\alpha(x)$ (coverage in the first batch of \ProtoSSV{})\;
    Run the batch to obtain records $\mathcal Z$; set $\MemE\gets\MemE\cup\mathcal Z$\;
    Update the posterior, level shift, and mixture weights; answer $\mathcal Q_t$ by $P_q(y)$\;
}
Score stored corrections on records from the new conditions\;
Assign these conditions to the best group, or form a new group\;
Refit the correction of that group on $\MemE^{(j)}$\;
Save $\MemEt{t}\gets\MemE$ and the updated knowledge memory $\MemKt{t}$\;
\end{algorithm}

\subsection{Notation}
\label{sec:Notation}
\begin{table*}[t]
\caption{
    \textbf{Notation by level.}
    For example, $\hat{y}_{q,t,n}$ denotes the predicted answer to question $q$ after $n$ requests in session $t$.
}
\label{tab:Notation_by_level}
\centering\small
\begin{tabularx}{\textwidth}{@{}p{2.3cm}p{4.9cm}Y@{}}
    \toprule
    Level & Notation & Meaning\\\midrule
    \rowcolor{catrow}[0pt][0pt]\multicolumn{3}{@{}l@{}}{\emph{Simulation domain}}\\
    Scenario type & $f$ & Traffic-interaction type within a condition.\\
    Condition & $x\in\mathcal X$; $x=(f,r,s,g,w)$ & Scenario type, route, speed, spacing, and weather setting.\\
    Run & $z=\Sim_\pi(x;\xi)$; $o(z)$ & Seeded closed-loop run of the frozen policy $\pi$; binary event indicator of a valid run.\\\addlinespace[2pt]
    \rowcolor{catrow}[0pt][0pt]\multicolumn{3}{@{}l@{}}{\emph{Questions}}\\
    Question & $q\in\mathcal Q_t$; $\mathcal Y_q$; $\gamma_q$ & Question of session $t$; its answer options; rule mapping rates to an option.\\
    Rates & $\mathcal X_{q,k}$, $o_{q,k}$, $\rho_{q,k}$; $\boldsymbol\rho_q$; $\Nrateq{q}$ & Scope, event, and rate $k$ of question $q$; rate vector; number of rates.\\
    Answers & $y\in\mathcal Y_q$, $y_q$, $\hat y_q$; $P_q(y)$; $\Acc$ & Option, reference answer, predicted answer; option probability; accuracy.\\\addlinespace[2pt]
    \rowcolor{catrow}[0pt][0pt]\multicolumn{3}{@{}l@{}}{\emph{Sessions}}\\
    Session & $t$; $\mathcal H_t$; $\mathcal Z_t$ & Session index; history of questions and records through session $t$; records collected in session $t$.\\
    Request & $n$; $x_{t,n}$, $z_{t,n}$; $\hat y_{q,t,n}$, $\Acc_{t,n}$ & Request index within a session; condition and record of request $n$; answer and accuracy after $n$ requests.\\
    Budget & $\Nreqt{t}$; $\Nreq$ & Request budget of session $t$; budget of a single session.\\\addlinespace[2pt]
    \rowcolor{catrow}[0pt][0pt]\multicolumn{3}{@{}l@{}}{\emph{Agent and memory}}\\
    Agent & $\VA$; $\VAAcquire$, $\VARead$, $\VAUpdate$ & Verification agent; its operations to acquire records, read answers from memory, and update knowledge.\\
    Memory & $\MemEt{t}$, $\MemKt{t}$; $\MemE$, $\MemK$; $\MemE^{(j)}$ & Episodic and knowledge memory after session $t$; their within-session forms; valid records from conditions in group $j$.\\\addlinespace[2pt]
    \rowcolor{catrow}[0pt][0pt]\multicolumn{3}{@{}l@{}}{\emph{Priors and corrections}}\\
    Elicited prior & $p(x)$, $\ell(x)$; $\beta_m(x)$ & Failure probability, log-odds, and effect of risk factor $m$ at condition $x$.\\
    Correction & $j$, $\mathcal X_j$; $a_j$, $\delta_j(x)$, $b_{j,m}$, $\theta_j$; $\mathcal I$; $\Lambda$ & Group and its conditions; overall shift, offsets for condition features, effect scales, and fitted parameters; rescaled factors, $\mathcal I=\{s,g\}$; penalty of the fit.\\
    Corrected prior & $\ell_j(x)$ & Log-odds at condition $x$ under the correction of group $j$.\\\addlinespace[2pt]
    \rowcolor{catrow}[0pt][0pt]\multicolumn{3}{@{}l@{}}{\emph{Acquisition and implementation}}\\
    Acquisition & $U(\MemE,\MemK)$, $\alpha(x)$ & Summed answer certainty and its expected gain from one run of condition $x$.\\
    Driving effects & $\beta_{f,s}$, $\beta_{f,g}$, $\beta_{f,sg}$, $\beta_r$, $\eta_f(x)$; $c_{j,\mathrm{fog}}$, $c_{j,\mathrm{night}}$ & Speed, spacing, interaction, route, and environmental effects. The last two coefficients are group offsets for fog and night.\\
    Counts & $\Nelic$, $\Ndraw$, $\Nbatch$; $\Nevent{x}{o}$, $\Nvalid{x}{o}$ & Prior elicitations, posterior draws, batches per \ProtoCV{} session; event and valid-run counts of condition $x$ for outcome $o$.\\
    \bottomrule
\end{tabularx}
\end{table*}

\Cref{tab:Notation_by_level} organizes the notation by level. The index $k$ identifies an event rate within a question, $n$ a request within a session, and $m$ a risk factor within a correction group.

\subsection{Driving Parameterization}
For a condition $x=(f,r,s,g,w)$, the elicited failure log-odds in \Cref{eq:correction} are
\begin{equation}
 \begin{aligned}
 \ell(x)={}&\beta_{f,0}+\beta_{f,s}(s)+\beta_{f,g}(g)\\
             &+\beta_{f,sg}(s,g)+\beta_r+\eta_f(x),
 \end{aligned}
 \label{eq:base}
\end{equation}
where $\beta_{f,0}$ is the baseline log-odds for scenario type $f$. The remaining terms capture speed, spacing, their interaction, route, and environmental effects, respectively. The environmental term $\eta_f(x)$ sums the elicited coefficients for the fog and night indicators active in $w$.

For the driving experiments, $\mathcal I=\{s,g\}$, with $\beta_s(x)=\beta_{f,s}(s)$ and $\beta_g(x)=\beta_{f,g}(g)$. Applying the group correction in \Cref{eq:correction} to the elicited coefficient means gives
\begin{equation}
 \begin{aligned}
 \ell_j(x)={}&\beta_{f,0}+a_j+b_{j,s}\beta_{f,s}(s)+b_{j,g}\beta_{f,g}(g)\\
               &+\beta_{f,sg}(s,g)+\beta_r+\eta_f(x)+\delta_j(x),
 \end{aligned}
 \label{eq:driving-correction}
\end{equation}
where $\delta_j(x)=c_{j,\mathrm{fog}}h_{\mathrm{fog}}(x)+c_{j,\mathrm{night}}h_{\mathrm{night}}(x)$ and each $h$ is the corresponding binary indicator. The corrected model retains the elicited standard deviations and the original interaction and route effects.

\subsection{Question Grounding}
The agent receives each question as plain text with its answer options. One LLM call converts the question into a structured query specifying the scenario type, question type, event or events, control levels for each scope, and answer rule. Each scope includes all levels of any unspecified control. The query defines the scopes $\mathcal X_{q,k}$, events $o_{q,k}$, and answer rule $\gamma_q$. If the query fails validation against the experimental domain, the LLM receives one opportunity to repair it.

The grounded queries match the hand-written queries in every field for 187 of 192 \failureSet{} questions and 46 of 50 \cvcTest{} questions. The mismatches concern scopes on \failureSet{} and answer rules on \cvcTest{}. To assess sensitivity to wording, we have the LLM paraphrase every fourth question. On this subset, exact agreement with the hand-written query falls from 56 of 61 questions with the original wording to 50 of 61 with the paraphrased wording. Since both versions derive from templates, this check provides limited evidence about grounding free-form user questions.

\subsection{Prior Elicitation and Posterior Inference}
Following AutoElicit~\cite{capstick2025autoelicit}, we use $\Nelic=10$ expert-style prompts per scenario type and event. Each prompt elicits Gaussian prior means and standard deviations for the intercept, speed, spacing, and active environmental effects. Speed--spacing interactions and route effects have zero-mean Gaussian priors with standard deviation 0.7. TestDrive and AutoElicit use the same mixture of these priors. Prior elicitation requires no simulator requests. All LLM calls use GLM-5.3 at temperature 0.3.

We update the logistic model using the likelihood of the observed outcomes from valid runs. We take $\Ndraw=4{,}000$ draws from a Laplace approximation to the posterior. For each draw, we apply the answer rule $\gamma_q$ to the resulting event rates to estimate the option probabilities in \Cref{eq:answer}.

\paragraph{Level calibration.}
Within each session, the reader fits one log-odds shift per event using valid records collected under the queried conditions in that session. It fits the shift using the single-parameter version of \Cref{eq:fit} with a unit penalty and adds it to every mixture component before answering questions or selecting experiments. The shift starts at zero before the first valid observation and is used only within the current session.

\subsection{Corrections, Mixtures, and Group Assignment}
Our implementation groups conditions by scenario type. Each group contains one or more scenario types and can span different routes, traffic settings, and weather conditions. Conditions in a group share a correction, which is applied to each condition's own elicited prior.

\paragraph{Fitting.}
We fit group corrections using coefficient means averaged across elicitations. For the all-weather experiments, we use $\theta_j=(a_j,b_{j,s}-1,b_{j,g}-1,c_{j,\mathrm{fog}},c_{j,\mathrm{night}})$ and $\Lambda=2\operatorname{diag}(0.05,1,1,1,1)$ in \Cref{eq:fit}. This penalty allows a larger adjustment to the overall level $a_j$ than to an individual effect at the same penalty cost. Clear-day experiments omit the environmental coefficients.

\paragraph{Mixture weights.}
At the start of a session, the LLM compares the description of the new conditions with the scenario descriptions in each stored group. It names an existing group when confident that the maneuver matches, returns \texttt{new} for a different maneuver, and returns \texttt{unsure} when it cannot determine a match.
The reader gives the selected group weight 0.8, the uncorrected prior 0.1, and the other groups, if any, a total of 0.1 before normalization. For \texttt{new}, it gives the uncorrected prior 0.8 and the stored groups a total of 0.1 before normalization. With \texttt{unsure} or an empty knowledge memory, it uses the uncorrected prior alone. As records arrive, the reader updates the weights using the components' approximate marginal likelihoods.

\begin{table*}[t]
\caption{
    \textbf{LLM prompts.}
    Role, input, and required output of each prompt.
    Prompts for grounding, planning, and answering also contain the shared description of the experimental domain.
    Every output is a JSON object.
}
\label{tab:LLM_prompts}
\centering\footnotesize
\begin{tabularx}{\textwidth}{@{}p{2.3cm}p{2.5cm}YY@{}}
    \toprule
    Prompt & Used by & Role and input & Output\\\midrule
    Prior elicitation & TestDrive, AutoElicit & One of ten expert-style descriptions of the prediction task; the scenario type, the event, and the list of logistic coefficients. & Mean and standard deviation of each coefficient, in log-odds.\\
    Question grounding & TestDrive & Write the query that a rate estimator runs, without answering; the question text and its options. & Scenario type, question type, event, scope, and answer rule.\\
    Planner & TestDrive & Experimenter who chooses every run of the batch; the least settled questions with their current answers and the candidate conditions with their values. & A reason and the conditions of the batch.\\
    Group proposal & TestDrive & Sort scenario types by the driving decision they require; the descriptions of each stored group and of the new conditions. & A stored group, \texttt{new}, or \texttt{unsure}, with a reason.\\\midrule
    Planning & ManipEvalAgent & Plan agent that evaluates the policy over several rounds; all question texts and the result summaries of earlier rounds. & An analysis and sub-aspects, each with its runs.\\
    Principles and hypotheses & PiEvo & Scientific team that searches for the conditions in which the policy drives worst; the question texts, the active principles, and recent outcomes. & Initial or new principles, and the conditions that a principle suggests.\\
    Answer & ManipEvalAgent, PiEvo, LLM only & Verification agent that answers from its runs; the method's findings and records, and one question with its options. LLM only receives no records. & An option with its supporting runs and a rationale.\\
    \bottomrule
\end{tabularx}
\end{table*}

\paragraph{Group assignment.}
At the end of the session, TestDrive scores each stored correction by the log-likelihood it assigns to the valid records from the new conditions. If the LLM proposed an existing group, that group receives a bonus of one nat. TestDrive assigns the new conditions to the highest-scoring group if its score exceeds the log-likelihood under the uncorrected prior. Otherwise, it creates a new group. It then refits the assigned group's correction using that group's pooled valid records, including those from the new conditions.

\subsection{Acquisition Batches and Intermediate Answers}
We approximate the acquisition value $\alpha(x)$ in \Cref{eq:voi} by reweighting the current posterior draws under each possible outcome of a run at $x$. The LLM planner receives the experimental domain, the questions with the most uncertain answers and their current predictions, and the highest-ranked candidate conditions with their acquisition values. We match the returned conditions to the domain, cap repeated requests for the same condition, and fill any remaining batch slots with the highest-ranked candidates.

In \ProtoSSVFull{}, each campaign uses nine batches of 16 requests, for 144 requests in total. The first batch provides coverage across question-relevant conditions, and the LLM selects the subsequent batches. In \ProtoCVFull{}, each session allocates $\lceil|\mathcal Q_t|/2\rceil=14$ requests across $\Nbatch=2$ LLM-selected batches. To obtain an intermediate answer after $n$ requests, we use the first $n$ requests of the same acquisition sequence.

\paragraph{Prompts.}
\Cref{tab:LLM_prompts} summarizes the prompts used by TestDrive and the baselines. We use the same prompt configuration across policies, question sets, and evaluation protocols.

\begin{table*}[t]
\caption{
    \textbf{Implemented methods and their sources.}
    Settings are for \ProtoSSVFull{} on the shared simulation interface.
}
\label{tab:Implemented_methods_and_their_sources}
\centering\footnotesize
\begin{tabularx}{\textwidth}{@{}>{\raggedright\arraybackslash}p{2.9cm}YY>{\raggedright\arraybackslash}p{4.3cm}@{}}
\toprule
Verification Method & Experiment Selection & Answer Basis & Settings\\\midrule
LLM only & No experiments. & The LLM answers the question directly. & Zero simulator requests.\\\addlinespace[2pt]
ActiveTesting~\cite{kossen2021active} & Sample the questioned conditions in proportion to their predicted loss. & Outcome surrogate fitted to acquired runs. & Logistic surrogate with a fixed Gaussian prior.\\\addlinespace[2pt]
AutoElicit~\cite{capstick2025autoelicit} & Sample the questioned conditions at random. & LLM-elicited logistic priors, updated with observations. & The 10 elicitations of TestDrive.\\\addlinespace[2pt]
ManipEvalAgent~\cite{chen2026manipevalagent} & Plan batches around aspects of the query and refine them using observed outcomes. & The LLM reads its findings with a statistical estimate or raw records. & 9 batches of 16 requests.\\\addlinespace[2pt]
PiEvo~\cite{pu2026pievo} & Use textual principles and Gaussian-process experts to select hypotheses. & The LLM reads its findings with a statistical estimate or raw records. & Start with 3 principles. Select 16 of 32 hypotheses per round.\\\midrule
\textbf{TestDrive (Ours)} & Start with coverage. The LLM uses acquisition scores to plan later batches. & LLM-grounded queries and a statistical reader with elicited priors and within-session level calibration. & 9 batches of 16 requests.\\
\bottomrule
\end{tabularx}
\end{table*}

\section{Implementation Details of the Baselines}
\label{sec:Implementation_Details_of_the_Baselines}


We adapt each experiment-based baseline to the same driving conditions, request budget, and outcome rules while retaining its approach to experiment selection or memory.
\Cref{tab:Implemented_methods_and_their_sources} summarizes the adaptations and their settings for \ProtoSSVFull{}. All reported results refer to these implementations.

\paragraph{ActiveTesting.}
Following ActiveTesting~\cite{kossen2021active}, we fit a surrogate to observed outcomes and sample question-relevant conditions in proportion to their predicted loss. We use a binary loss for each run, indicating driving failure on \failureSet{} or occurrence of the queried event on \cvcTest{}.
The surrogate uses the statistical reader's logistic model with a fixed zero-mean Gaussian prior. Before the first request, the reader answers from this prior alone.
Our adaptation omits the original method's unbiased risk estimator.

\paragraph{AutoElicit.}
We use the same ten expert-style prompts and elicited priors as TestDrive, a smaller prompt ensemble than in the original AutoElicit method~\cite{capstick2025autoelicit}.
Each prompt elicits means and standard deviations for the logistic coefficients. The reader combines the resulting priors into a mixture and updates it with observed outcomes.
For each request, AutoElicit samples a question uniformly, then samples one of its scopes and a condition within that scope.

\paragraph{ManipEvalAgent.}
Following ManipEvalAgent~\cite{chen2026manipevalagent}, the planner breaks the question set into aspects to investigate, aggregates outcomes by aspect, and uses these findings to plan the next batch.
In \ProtoSSVFull{}, it plans nine batches of 16 requests from the shared condition space.
The planner derives its findings directly from the returned simulation records, dispensing with task-code generation and VLM-based video assessment in the original manipulation setting.

\paragraph{PiEvo.}
PiEvo starts with three textual principles, each paired with a Gaussian process expert that operates on embedding features.
In each round of \ProtoSSVFull{}, it proposes 32 hypotheses and selects 16 using the original information-directed rule~\cite{pu2026pievo}. A surprising outcome can trigger the addition of a new principle.
The discovery objective is run severity, $1-\text{driving score}/100$, on \failureSet{} and occurrence of the queried event on \cvcTest{}. We evaluate the resulting answers by question accuracy, which these discovery objectives do not directly optimize.

\paragraph{LLM only.}
The same LLM used by TestDrive for question grounding and prior elicitation answers directly from the question text and answer options. It uses no tools or simulator requests, providing a measure of answer accuracy before any experimental evidence is available.

\paragraph{Answer procedures.}
All methods receive the same questions. TestDrive grounds the original question text with an LLM (\Cref{sec:Implementation_Details_of_TestDrive}), and LLM only answers that text directly.
ActiveTesting and AutoElicit use the stored structured queries, bypassing the grounding step, and return the most probable option under their statistical reader.

ManipEvalAgent and PiEvo receive question wording that states the control levels explicitly. For each method, we evaluate two LLM answer variants. The first receives the method's findings and a statistical estimate. The second receives its findings and raw simulation records.
For each \ProtoSSVFull{} campaign, we select the variant with the higher accuracy at 144 requests and report that same variant at every evaluated request count. This retrospective selection favors these two baselines.

\paragraph{Continual protocol.}
In \ProtoCVFull{}, all methods receive the same sequence of sessions, with a budget of 14 requests per session for methods that run experiments.
ActiveTesting and AutoElicit answer using their respective priors for the new scenario type and any records collected in the current session.
ManipEvalAgent carries forward its records and findings. PiEvo carries forward its records, principles, and beliefs.
Both use the second answer variant throughout this protocol, incorporating the state retained from earlier sessions.

\section{Additional Results}
\label{sec:Additional_Results}

\subsection{Single-Session Verification Accuracy}
\label{sec:Single-Session_Verification_Accuracy}

\begin{table*}[t]
\caption{\textbf{\ProtoSSVFull{}: accuracy across campaigns.} Mean, lowest, and highest accuracy (\%) over the nine campaigns of each method after 144 requests. Per column, \textbf{best} and \underline{second best}.}
\label{tab:Single-Session_Verification_SSV_accuracy_across_campaigns}
\centering\footnotesize
\setlength{\tabcolsep}{4pt}
\begin{tabular}{@{}l*{3}{c}@{\hspace{10pt}}*{3}{c}@{\hspace{14pt}}*{3}{c}@{\hspace{10pt}}*{3}{c}@{}}
\toprule
\multicolumn{1}{r}{Driving Policy} & \multicolumn{6}{c}{\textbf{SimLingo}~\cite{renz2025simlingo}} & \multicolumn{6}{c}{\textbf{ORION}~\cite{fu2025orion}}\\
\cmidrule(lr){2-7}\cmidrule(l){8-13}
\multicolumn{1}{r}{QA Set} & \multicolumn{3}{c}{\failureSet{}} & \multicolumn{3}{c}{\cvcTest{}} & \multicolumn{3}{c}{\failureSet{}} & \multicolumn{3}{c}{\cvcTest{}}\\
\cmidrule(lr){2-4}\cmidrule(lr){5-7}\cmidrule(lr){8-10}\cmidrule(l){11-13}
Verification Method & Mean & Min & Max & Mean & Min & Max & Mean & Min & Max & Mean & Min & Max\\\midrule
ActiveTesting~\cite{kossen2021active} & 57.1 & 43.8 & 61.5 & 64.9 & 60.0 & 72.0 & 60.2 & \underline{52.6} & 66.7 & 74.9 & 68.0 & \underline{80.0}\\
AutoElicit~\cite{capstick2025autoelicit} & \underline{63.6} & \underline{56.8} & 65.6 & \underline{71.1} & \underline{66.0} & \underline{80.0} & 57.1 & 51.0 & 66.7 & \underline{83.8} & \underline{74.0} & \textbf{90.0}\\
ManipEvalAgent~\cite{chen2026manipevalagent} & 58.1 & 55.7 & 62.0 & 64.9 & 56.0 & 72.0 & \underline{63.9} & 51.0 & \underline{71.4} & 69.8 & 62.0 & 74.0\\
PiEvo~\cite{pu2026pievo} & 53.4 & 40.1 & \underline{66.1} & 58.0 & 54.0 & 64.0 & 52.0 & 45.3 & 58.3 & 61.6 & 52.0 & 68.0\\
\midrule
\textbf{TestDrive (Ours)} & \textbf{67.3} & \textbf{62.0} & \textbf{72.4} & \textbf{77.3} & \textbf{70.0} & \textbf{82.0} & \textbf{68.1} & \textbf{53.1} & \textbf{73.4} & \textbf{86.4} & \textbf{82.0} & \textbf{90.0}\\
\bottomrule
\end{tabular}
\end{table*}

Each method receives the full question set before acquisition and uses the same prompts and answer procedure across driving policies. For each policy and question set, we run nine campaigns per experiment-based method and run the LLM-only baseline once.
All campaigns for a given policy draw from the same pool of recorded agent runs. Across campaigns, we vary the random seed and the order in which runs are returned for each condition. Replay cycles through a condition's records when they are exhausted. A record returned again counts as a new observation, and such repeats account for under 1\% of TestDrive's requests. A request for a condition with no records counts against the budget and returns no outcome. LLM outputs are sampled during each campaign, except for the elicited priors and grounded queries, which are computed once and reused.

\Cref{tab:Single-Session_Verification_SSV_accuracy_across_campaigns} reports the mean, minimum, and maximum accuracy across campaigns at 144 requests.

\begin{table*}[t]
\caption{\textbf{Accuracy by weather setting and scenario.} Accuracy (\%) on \failureSet{} with SimLingo after 144 requests, averaged over nine campaigns per method. The second row gives the number of questions. Per column, \textbf{best} and \underline{second best}, excluding LLM only.}
\label{tab:Accuracy_by_weather_setting_and_scenario}
\centering\footnotesize
\setlength{\tabcolsep}{2.6pt}
\begin{tabular}{@{}lcccc@{\hspace{8pt}}ccccccc@{\hspace{8pt}}c@{}}
\toprule
 & \multicolumn{4}{c}{Weather setting} & \multicolumn{7}{c}{Scenario} & \\
\cmidrule(lr){2-5}\cmidrule(lr){6-12}
Method & \shortstack{Clear\\day} & \shortstack{Clear\\night} & \shortstack{Foggy\\day} & \shortstack{Foggy\\night} & \shortstack{Unprotected\\left turn} & \shortstack{Cyclist\\passing} & \shortstack{Cyclist\\crossing} & \shortstack{Signalized\\right turn} & \shortstack{Unsignalized\\left turn} & \shortstack{Unsignalized\\right turn} & \shortstack{Signalized left\\turn into traffic} & All\\
\emph{Questions} & 48 & 48 & 48 & 48 & 27 & 27 & 28 & 27 & 27 & 28 & 28 & 192\\\midrule
LLM only & 41.7 & 43.8 & 39.6 & 41.7 & 33.3 & 40.7 & 35.7 & 51.9 & 29.6 & 50.0 & 50.0 & 41.7\\\midrule
ActiveTesting~\cite{kossen2021active} & 59.3 & 55.8 & 60.9 & 52.5 & 64.6 & \textbf{65.0} & 57.1 & 43.6 & 47.7 & 57.1 & \underline{64.3} & 57.1\\
AutoElicit~\cite{capstick2025autoelicit} & \underline{63.0} & \underline{67.1} & 62.3 & \underline{62.0} & \textbf{71.2} & 51.4 & \textbf{72.2} & \underline{61.7} & \underline{51.0} & \underline{74.2} & 62.7 & \underline{63.6}\\
ManipEvalAgent~\cite{chen2026manipevalagent} & 58.6 & 54.2 & \underline{63.2} & 56.5 & 58.0 & \underline{64.2} & 64.3 & 53.5 & 49.4 & 53.2 & 63.9 & 58.1\\
PiEvo~\cite{pu2026pievo} & 52.8 & 52.3 & 53.2 & 55.1 & 58.0 & 58.8 & 43.3 & 55.6 & 49.8 & 56.0 & 52.4 & 53.4\\
\midrule
\textbf{TestDrive (Ours)} & \textbf{67.1} & \textbf{72.9} & \textbf{63.9} & \textbf{65.3} & \underline{67.1} & 53.9 & \underline{71.4} & \textbf{62.6} & \textbf{58.4} & \textbf{84.5} & \textbf{72.2} & \textbf{67.3}\\
\bottomrule
\end{tabular}
\end{table*}

\paragraph{Weather settings and scenario types.}
\Cref{tab:Accuracy_by_weather_setting_and_scenario} breaks down mean accuracy on SimLingo's \failureSet{} at 144 requests by weather setting and scenario type.
TestDrive ranks first in all four weather settings and in four of the seven scenario types. It ranks second to AutoElicit on unprotected left turns and cyclist crossing. On cyclist passing, ActiveTesting, ManipEvalAgent, and PiEvo achieve higher accuracy than TestDrive.

\begin{table*}[t]
\caption{\textbf{Component ablation in \ProtoSSVFull{}.} Accuracy (\%) is averaged over nine campaigns at each request budget. Both TestDrive configurations use question-directed acquisition and LLM-grounded queries. The final row adds within-session level calibration. Bold marks the highest accuracy in each column.}
\label{tab:Component_ablation_in_Single-Session_Verification_SSV}
\centering\footnotesize
\setlength{\tabcolsep}{4pt}
\begin{tabular}{@{}l*{4}{c}@{\hspace{10pt}}*{4}{c}@{\hspace{14pt}}*{4}{c}@{\hspace{10pt}}*{4}{c}@{}}
\toprule
\multicolumn{1}{r}{Driving Policy} & \multicolumn{8}{c}{\textbf{SimLingo}~\cite{renz2025simlingo}} & \multicolumn{8}{c}{\textbf{ORION}~\cite{fu2025orion}}\\
\cmidrule(lr){2-9}\cmidrule(l){10-17}
\multicolumn{1}{r}{QA Set} & \multicolumn{4}{c}{\failureSet{}} & \multicolumn{4}{c}{\cvcTest{}} & \multicolumn{4}{c}{\failureSet{}} & \multicolumn{4}{c}{\cvcTest{}}\\
\cmidrule(lr){2-5}\cmidrule(lr){6-9}\cmidrule(lr){10-13}\cmidrule(l){14-17}
Configuration & 16 & 48 & 96 & 144 & 16 & 48 & 96 & 144 & 16 & 48 & 96 & 144 & 16 & 48 & 96 & 144\\\midrule
AutoElicit~\cite{capstick2025autoelicit} & 51.3 & 57.4 & 61.2 & 63.6 & 52.4 & 62.7 & 68.4 & 71.1 & 41.1 & 48.6 & 54.3 & 57.1 & 49.8 & 64.0 & 75.8 & 83.8\\
+ Acquisition & 51.0 & 56.2 & 63.4 & \textbf{69.3} & 50.2 & 60.2 & 67.3 & 72.2 & 42.8 & 49.9 & 58.3 & 63.4 & 49.3 & 64.7 & 78.9 & 84.2\\
\textbf{+ Level calibration} & \textbf{53.0} & \textbf{59.8} & \textbf{65.0} & 67.3 & \textbf{60.2} & \textbf{69.1} & \textbf{74.0} & \textbf{77.3} & \textbf{56.0} & \textbf{62.2} & \textbf{66.1} & \textbf{68.1} & \textbf{63.1} & \textbf{78.7} & \textbf{84.4} & \textbf{86.4}\\

\bottomrule
\end{tabular}
\end{table*}

\paragraph{Component ablation.}
\Cref{tab:Component_ablation_in_Single-Session_Verification_SSV} compares AutoElicit with two configurations of TestDrive. The \emph{+ Acquisition} row uses TestDrive's planner and LLM-grounded queries, with level calibration disabled for both planning and answering. AutoElicit uses stored structured queries. At 144 requests on ORION's \failureSet{}, the uncalibrated planner scores 6.3 percentage points above AutoElicit.
Adding level calibration to acquisition improves accuracy by 2.0 to 13.8 points at 16 requests across the four policy and question-set combinations. At 144 requests on SimLingo's \failureSet{}, it reduces accuracy by 2.0 points.

\subsection{Analyses of Single-Session Campaigns}
\label{sec:Analyses_of_Single-Session_Campaigns}

We reanalyze the nine SimLingo campaigns per experiment-based method reported in \Cref{tab:Single-Session_Verification_SSV_final-answer_accuracy_across_request_budgets}. We average results across campaigns without additional simulator runs or LLM calls. The question-type and budget analyses use each method's reported answers.

\begin{table*}[t]
\caption{\textbf{Failure-map error by number of requests $n$.} Brier scores compare the shared reader's estimates with reference outcomes, and LL gives log loss at $n=144$. Both are averaged over nine campaigns per method, and lower is better. Per column, \textbf{best} and \underline{second best}. Reference rows are independent of $n$.}
\label{tab:Failure-map_error_by_number_of_requests_n}
\centering\footnotesize
\setlength{\tabcolsep}{3pt}
\begin{tabular*}{\textwidth}{@{\extracolsep{\fill}}lrrrrrrrrrrrr@{}}
\toprule
 & \multicolumn{6}{c}{\failureSet{} (conditions)} & \multicolumn{6}{c}{\cvcTest{} (outcome--condition pairs)}\\
\cmidrule(lr){2-7}\cmidrule(l){8-13}
Method & 0 & 16 & 48 & 96 & 144 & LL & 0 & 16 & 48 & 96 & 144 & LL\\
\midrule
ActiveTesting~\cite{kossen2021active} & \underline{0.250} & \underline{0.226} & 0.217 & 0.203 & 0.196 & 0.578 & \underline{0.248} & 0.214 & 0.186 & 0.170 & 0.164 & 0.503\\
AutoElicit~\cite{capstick2025autoelicit} & \textbf{0.248} & 0.227 & \underline{0.208} & \underline{0.198} & \underline{0.192} & \underline{0.568} & \textbf{0.223} & \underline{0.204} & \underline{0.180} & \underline{0.165} & \underline{0.158} & \underline{0.487}\\
ManipEvalAgent~\cite{chen2026manipevalagent} & \underline{0.250} & 0.227 & 0.213 & 0.206 & 0.201 & 0.589 & \underline{0.248} & 0.206 & 0.184 & 0.174 & 0.165 & 0.504\\
PiEvo~\cite{pu2026pievo} & \underline{0.250} & 0.233 & 0.218 & 0.212 & 0.211 & 0.610 & \underline{0.248} & 0.221 & 0.205 & 0.196 & 0.191 & 0.565\\
\midrule
\textbf{TestDrive (Ours)} & \textbf{0.248} & \textbf{0.216} & \textbf{0.207} & \textbf{0.194} & \textbf{0.186} & \textbf{0.557} & \textbf{0.223} & \textbf{0.179} & \textbf{0.168} & \textbf{0.161} & \textbf{0.156} & \textbf{0.483}\\
\midrule
Reference leave-one-out & - & - & - & - & 0.143 & 0.452 & - & - & - & - & 0.122 & 0.400\\
In-sample rate (unreachable) & - & - & - & - & 0.085 & 0.246 & - & - & - & - & 0.070 & 0.204\\
Scenario mean of reference runs & - & - & - & - & 0.208 & 0.605 & - & - & - & - & 0.168 & 0.506\\
\bottomrule
\end{tabular*}
\end{table*}

\paragraph{Rate-estimation error.}
To assess how accurately event probabilities can be estimated from each method's records, we fit the statistical reader from \Cref{sec:Implementation_Details_of_TestDrive} to those records. The reader uses the shared elicited prior for TestDrive and AutoElicit, a generic prior for the other methods, and level calibration only for TestDrive. The resulting scores therefore reflect differences in the acquired records, priors, and calibration.

For each method, campaign, and request count, we score the reader's posterior mean event probabilities against hidden reference outcomes using the Brier score. On \failureSet{}, each unit is a condition. On \cvcTest{}, within each scenario type we pair every outcome mentioned in its questions with every condition covered by any of those questions. We keep units with at least two valid reference observations, average scores within each unit, and weight units equally.
\Cref{tab:Failure-map_error_by_number_of_requests_n} also reports the leave-one-out rate within each unit, smoothed with half a pseudo-observation per outcome, the in-sample rate, and the scenario mean, all computed from reference runs alone.

TestDrive has the lowest Brier score among the evaluated methods on both sets at every evaluated budget from 16 requests onward. On both sets, its largest margin over the best baseline occurs at 16 requests.
At 144 requests on \failureSet{}, TestDrive scores 0.186, compared with 0.192 for the best baseline (AutoElicit) and 0.143 for the leave-one-out reference estimate.

\begin{table*}[t]
\caption{
    \textbf{Correct answers by question type at $\Nreq=144$.}
    Mean number of correct answers over nine campaigns on SimLingo.
    Chance gives the expected number under uniform random choice.
    Comparison questions on \failureSet{} are grouped by the direction of the reference answer.
    Per row, \textbf{best} and \underline{second best}.
}
\label{tab:Correct_answers_by_question_type_at_Nreq=144}
\centering\footnotesize
\setlength{\tabcolsep}{3pt}
\begin{tabular*}{\textwidth}{@{\extracolsep{\fill}}lrrrrrrr@{}}
\toprule
Category & Questions & Chance & ActiveTesting~\cite{kossen2021active} & AutoElicit~\cite{capstick2025autoelicit} & ManipEvalAgent~\cite{chen2026manipevalagent} & PiEvo~\cite{pu2026pievo} & TestDrive\\
\midrule
\multicolumn{8}{@{}l}{\emph{\failureSet{}}}\\
All questions & 192 & 53.7 & 109.7 & \underline{122.1} & 111.6 & 102.4 & \textbf{129.2}\\
Frequency & 68 & 19.5 & \underline{42.2} & 40.4 & 42.0 & 36.0 & \textbf{44.3}\\
Comparison & 101 & 29.1 & 53.4 & \underline{67.8} & 57.6 & 56.9 & \textbf{71.8}\\
\quad answer: riskier when faster or closer & 66 & 18.7 & 26.2 & \underline{40.3} & 33.1 & 38.9 & \textbf{43.9}\\
\quad answer: about the same & 30 & 8.9 & 26.8 & \underline{27.2} & 21.9 & 15.6 & \textbf{27.8}\\
\quad answer: reverse direction & 5 & 1.5 & 0.4 & 0.2 & \textbf{2.6} & \underline{2.4} & 0.1\\
Threshold & 23 & 5.0 & \textbf{14.0} & \underline{13.9} & 12.0 & 9.6 & 13.1\\
\midrule
\multicolumn{8}{@{}l}{\emph{\cvcTest{}}}\\
All questions & 50 & 18.0 & 32.4 & \underline{35.6} & 32.4 & 29.0 & \textbf{38.7}\\
Frequency: compliance verdict & 14 & 7.0 & 8.4 & 8.2 & \textbf{10.2} & \underline{9.0} & 8.9\\
Frequency: rate interval & 12 & 3.0 & 7.4 & \underline{8.6} & 7.2 & 5.7 & \textbf{9.0}\\
Condition comparison & 14 & 4.7 & 8.7 & \underline{10.7} & 7.9 & 8.6 & \textbf{11.8}\\
Outcome comparison & 10 & 3.3 & 7.9 & \underline{8.1} & 7.1 & 5.8 & \textbf{9.0}\\
\bottomrule
\end{tabular*}
\end{table*}

\paragraph{Question types.}
\Cref{tab:Correct_answers_by_question_type_at_Nreq=144} reports the mean number of correct answers at 144 requests for the question types in \Cref{sec:Question_Sets_and_Reference_Answers}.
On \failureSet{}, TestDrive ranks first on both frequency and comparison questions, which together account for 169 of the 192 questions. It correctly answers an average of 44.3 of 68 frequency questions and 71.8 of 101 comparison questions. AutoElicit answers 40.4 and 67.8 correctly, respectively.
On \cvcTest{}, TestDrive ranks first in three of the four categories: rate intervals, condition comparisons, and outcome comparisons.
It ranks third on \failureSet{} threshold questions (13.1 of 23) and \cvcTest{} compliance verdicts (8.9 of 14). In each case, the gap to the best method is at most 1.3 correct answers on average.

\paragraph{Budget efficiency.}
We compare TestDrive's mean accuracy at intermediate budgets with each baseline's mean accuracy at the full budget of 144 requests (\Cref{tab:Single-Session_Verification_SSV_final-answer_accuracy_across_request_budgets}).
At 48 requests, TestDrive exceeds the 144-request accuracy of ActiveTesting, ManipEvalAgent, and PiEvo on both question sets.
At 96 requests, it reaches 65.0\% on \failureSet{} and 74.0\% on \cvcTest{}, exceeding even the best baseline at 144 requests on each set (63.6\% and 71.1\%, respectively).

\begin{table*}[t]
\caption{\textbf{Cost of one \ProtoSSVFull{} campaign at $\Nreq=144$.} Values are averaged over nine campaigns per method. Calls and Tokens cover LLM usage before the answer stage, and Answer gives the tokens used to produce the answers. Sim.\ is the total simulation time of the requested runs, and Invalid counts requests without a valid run.}
\label{tab:Cost_of_one_Single-Session_Verification_SSV_campaign_at_Nreq=144}
\centering\footnotesize
\setlength{\tabcolsep}{3pt}
\begin{tabular*}{\textwidth}{@{\extracolsep{\fill}}lrrrrrrrrrr@{}}
\toprule
 & \multicolumn{5}{c}{\failureSet{}} & \multicolumn{5}{c}{\cvcTest{}}\\
\cmidrule(lr){2-6}\cmidrule(l){7-11}
Method & Calls & Tokens (k) & Sim.\ (h) & Invalid & Answer (k) & Calls & Tokens (k) & Sim.\ (h) & Invalid & Answer (k)\\
\midrule
ActiveTesting~\cite{kossen2021active} & 0 & 0.0 & 19.4 & 3.9 & 0 & 0 & 0.0 & 20.1 & 6.8 & 0\\
AutoElicit~\cite{capstick2025autoelicit} & 100 & 99.5 & 17.6 & 3.4 & 0 & 215 & 215.4 & 17.7 & 6.9 & 0\\
ManipEvalAgent~\cite{chen2026manipevalagent} & 9.2 & 163.2 & 16.6 & 3.4 & 3,321.6 & 9 & 77.6 & 15.1 & 4.0 & 1,427.6\\
PiEvo~\cite{pu2026pievo} & 15.9 & 272.6 & 22.1 & 1.3 & 2,592.8 & 17.7 & 140.2 & 22.8 & 15.4 & 1,304.1\\
\midrule
\textbf{TestDrive (Ours)} & 300 & 555.8 & 16.4 & 7.4 & 0 & 274 & 380.9 & 17.3 & 9.4 & 0\\
\bottomrule
\end{tabular*}
\end{table*}

\paragraph{Computational cost.}
\Cref{tab:Cost_of_one_Single-Session_Verification_SSV_campaign_at_Nreq=144} reports mean LLM usage, total simulation time, and invalid requests per 144-request campaign.
TestDrive's LLM calls cover the prior elicitation it shares with AutoElicit, question grounding, and eight planner calls. We charge the full cost of elicitation and grounding to each campaign, although their outputs are reused across campaigns.

On \failureSet{}, TestDrive uses 555.8k tokens before answering, the highest count among the evaluated methods. Its statistical reader then answers without further LLM calls.
The answer stages of ManipEvalAgent and PiEvo use 3,321.6k and 2,592.8k tokens, respectively, counting both evaluated answer variants for each method.
\Cref{sec:Simulator_Configuration_and_Experimental_Domain} reports the GPU-hours used to collect the recorded runs.

\subsection{Continual Verification Accuracy}
\label{sec:Continual_Verification_Accuracy}

\begin{figure}[t]
\centering\includegraphics[width=\linewidth]{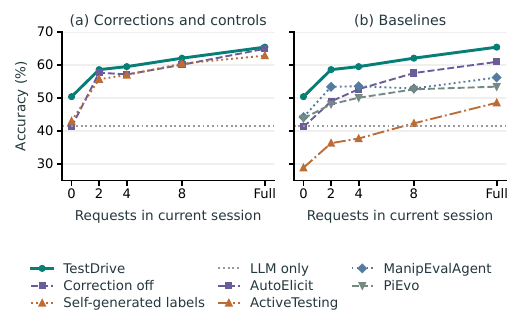}
\caption{\textbf{\ProtoCVFull{}: accuracy on the newly introduced conditions.} Sessions 2--7 of the seven scenarios, averaged over 24 scenario orders. (a) TestDrive and its two controls, which share priors, grounding, and acquisition. (b) TestDrive and the baselines. The dotted line is LLM only.}
\label{fig:Continual_Verification_CV_accuracy_on_the_newly_introduced_conditions}
\end{figure}

We evaluate 24 orders of the seven scenario types in \failureSet{}. Each session introduces one scenario type and asks questions only about its conditions.
TestDrive's reader uses run records from the current conditions. Before the first request in a session, earlier sessions can therefore affect its answers only through the knowledge memory $\MemKt{t-1}$. The correction-off control retains episodic memory and keeps knowledge memory empty.

We report accuracy after 0, 2, 4, 8, and 14 requests in the current session. Aggregate results cover sessions 2 through 7, after TestDrive's first knowledge update.
Within each scenario order, the $i$-th request for a given condition returns the same recorded run to every method and control that requests that condition for the $i$-th time.
\Cref{fig:Continual_Verification_CV_accuracy_on_the_newly_introduced_conditions} plots the results from \Cref{tab:Knowledge_transfer_in_Continual_Verification_CV_accuracy_on_the_arriving_scenario,tab:Component_ablation_in_Continual_Verification_CV}.

\paragraph{Self-generated labels control.}
For each valid run, this control samples a binary label from its own predicted event probability. It uses the sampled label to update knowledge memory and the measured outcome to answer questions about the current conditions.

\begin{table}[t]
\caption{\textbf{Correction gain by arriving scenario.} Gain is the accuracy difference between TestDrive and correction off in percentage points, averaged over sessions 2 to 7. The group columns count sessions in which the LLM proposed an existing group and those in which the update confirmed it.}
\label{tab:Correction_gain_by_arriving_scenario}
\centering\footnotesize
\setlength{\tabcolsep}{3.5pt}
\begin{tabular}{@{}lrrrr@{}}
\toprule
 & \multicolumn{2}{c}{Group} & \multicolumn{2}{c}{Gain}\\
\cmidrule(lr){2-3}\cmidrule(l){4-5}
Scenario type & proposed & confirmed & at 0 & at full\\\midrule
Unsignalized right turn & 18 & 15 & +20.6 & $-$2.6\\
Unprotected left turn & 16 & 12 & +17.2 & $-$6.4\\
Unsignalized left turn & 17 & 15 & +15.3 & +2.5\\
Signalized right turn & 13 & 8 & +10.3 & +5.5\\
Signalized left turn into traffic & 8 & 5 & +7.8 & +0.7\\
Cyclist passing & 0 & 0 & +3.2 & +3.2\\
Cyclist crossing & 5 & 0 & $-$8.3 & +0.6\\

\bottomrule
\end{tabular}
\end{table}

\begin{table}[t]
\caption{\textbf{Accuracy by session position.} Accuracy (\%) on new conditions by number of requests in the current session, averaged over 24 scenario orders. Gain at 0 is the difference between TestDrive and correction off in percentage points.}
\label{tab:Accuracy_by_session_position}
\centering\footnotesize
\setlength{\tabcolsep}{3.6pt}
\begin{tabular}{@{}lrrrrrrrr@{}}
\toprule
 & \multicolumn{7}{c}{Session} & \\
\cmidrule(lr){2-8}
Requests & 1 & 2 & 3 & 4 & 5 & 6 & 7 & 2--7\\
\midrule
\multicolumn{9}{@{}l}{Correction off}\\
\quad 0 & 40.5 & 41.5 & 39.3 & 40.0 & 42.9 & 42.4 & 41.3 & 41.2\\
\quad 2 & 56.6 & 56.3 & 56.6 & 55.2 & 62.1 & 56.5 & 59.5 & 57.7\\
\quad 4 & 56.9 & 57.1 & 54.7 & 56.4 & 58.0 & 59.1 & 57.5 & 57.1\\
\quad 8 & 60.5 & 57.4 & 62.2 & 61.1 & 59.2 & 62.9 & 57.7 & 60.1\\
\quad Full & 64.5 & 64.8 & 67.5 & 65.7 & 61.8 & 66.4 & 63.3 & 64.9\\
\midrule
\multicolumn{9}{@{}l}{TestDrive}\\
\quad 0 & 40.5 & 44.6 & 47.0 & 51.8 & 50.1 & 57.4 & 51.6 & 50.4\\
\quad 2 & 56.2 & 60.3 & 61.1 & 53.8 & 58.0 & 58.8 & 59.6 & 58.6\\
\quad 4 & 56.6 & 57.7 & 60.8 & 56.8 & 59.0 & 62.0 & 60.7 & 59.5\\
\quad 8 & 60.1 & 59.2 & 60.1 & 60.5 & 65.4 & 63.1 & 64.2 & 62.1\\
\quad Full & 63.7 & 61.8 & 63.4 & 64.9 & 65.4 & 69.8 & 67.2 & 65.4\\
\midrule
Gain at 0 & +0.0 & +3.1 & +7.7 & +11.8 & +7.2 & +15.1 & +10.4 & +9.2\\

\bottomrule
\end{tabular}
\end{table}

\paragraph{Gain by scenario and by session.}
Correction gain is the difference in accuracy between TestDrive and correction off.
\Cref{tab:Correction_gain_by_arriving_scenario,tab:Accuracy_by_session_position} report gains by arriving scenario type and session position, respectively. The session-level results are plotted in \Cref{fig:Learning_action-level_prior_corrections_from_verification_experience}(c) and \Cref{fig:Learned_corrections_improve_initial_answers_on_new_scenarios}.

On SimLingo, corrections improve zero-request accuracy for six of the seven arriving scenario types. Across sessions 2 through 7, the zero-request gain increases by an estimated 1.5 percentage points per preceding scenario type. After subtracting the mean gain for each arriving type, the estimated increase is 1.0 point. Thus, a positive trend remains after accounting for which scenario types arrive at each session position.

\paragraph{Component ablation.}
In \Cref{tab:Component_ablation_in_Continual_Verification_CV}, each configuration selects its own requests from the same recorded pool across the same 24 scenario orders. The second row adds question-directed acquisition with level calibration disabled. The fourth row fits one correction shared by all earlier scenario types.

We also evaluate two alternative designs on the records already collected by TestDrive. With these records held fixed, transferring a group's pooled failure rate in place of its correction lowers zero-request accuracy from 50.4\% to 36.3\%. Removing the LLM group proposal lowers it from 50.4\% to 44.7\%.

\begin{table}[t]
\caption{\textbf{Component ablation in \ProtoCVFull{} on ORION: accuracy (\%) on newly introduced conditions.} The configurations of \Cref{tab:Component_ablation_in_Continual_Verification_CV} are evaluated on ORION's clear-day questions under the same protocol. ActiveTesting is shown for comparison. Per column, \textbf{best} and \underline{second best} among the first five rows.}
\label{tab:Component_ablation_in_Continual_Verification_CV_on_ORION}
\centering\footnotesize
\setlength{\tabcolsep}{3.2pt}
\begin{tabular}{@{}lccccc@{}}
\toprule
 & \multicolumn{5}{c}{Requests in the current session}\\
\cmidrule(l){2-6}
Configuration & 0 & 2 & 4 & 8 & Full\\\midrule
AutoElicit~\cite{capstick2025autoelicit} & 33.1 & 39.2 & 44.0 & 51.0 & 56.1\\
+ Acquisition & 33.1 & 41.5 & 45.9 & 53.2 & 58.3\\
+ Level calibration & 33.1 & 49.4 & \underline{56.7} & 58.6 & \textbf{63.4}\\
+ Global correction & \textbf{53.2} & \underline{54.2} & 56.1 & \underline{59.4} & 60.8\\
\textbf{+ Action-group correction} & \underline{49.9} & \textbf{55.7} & \textbf{57.5} & \textbf{59.9} & \underline{61.8}\\
\midrule
Self-generated labels & 34.3 & 50.9 & 55.4 & 58.6 & 61.7\\
ActiveTesting~\cite{kossen2021active} & 52.5 & 51.1 & 52.6 & 55.7 & 58.5\\

\bottomrule
\end{tabular}
\end{table}

\paragraph{Continual verification on ORION.}
\Cref{tab:Component_ablation_in_Continual_Verification_CV_on_ORION} repeats the ablation on ORION's clear-day questions.
Before any request, action-group corrections raise accuracy from 33.1\% to 49.9\%. A single shared correction reaches 53.2\%, suggesting that much of ORION's prior error is shared across scenario types.
Action-group corrections perform best at two to eight requests, while correction off is slightly higher at the full budget.

\section{Recorded Knowledge Updates}
\label{sec:Recorded_Knowledge_Updates}

We trace how TestDrive assigns new conditions to correction groups and updates the fitted corrections during \ProtoCVFull{} on SimLingo. \Cref{sec:Implementation_Details_of_TestDrive} describes the fitting procedure and mixture settings.

\paragraph{A recorded sequence.}
\begin{table}[t]
\caption{
    \textbf{Fitted corrections of the recorded order.}
    Knowledge memory after session 7 of the first scenario order of \ProtoCVFull{} on SimLingo.
    Each group lists its runs with the valid ones in parentheses, its level shift $a_j$, speed scale $b_{j,s}$, spacing scale $b_{j,g}$, and offsets for fog and night, and below them its scenarios in order of arrival.
    Without a correction, the shift and offsets are 0, and the scales are 1.
}
\label{tab:Fitted_corrections_of_the_recorded_order}
\centering\footnotesize
\setlength{\tabcolsep}{0pt}
\begin{tabular*}{\columnwidth}{@{\extracolsep{\fill}}lcrrrrr@{}}
\toprule
Group & Runs (valid) & $a_j$ & $b_{j,s}$ & $b_{j,g}$ & $c_{j,\mathrm{fog}}$ & $c_{j,\mathrm{night}}$\\\midrule
G0 & 28 (26) & $-$0.68 & 0.31 & 1.20 & $+$0.22 & $-$0.19\\
\multicolumn{7}{@{}l@{}}{\makebox[0pt][l]{\parbox[t]{\columnwidth}{\raggedright\hangindent=1em\hangafter=0\emph{Cyclist passing, cyclist crossing}}}}\\
\addlinespace[2pt]
G1 & 56 (54) & $+$1.63 & 0.95 & 2.06 & $-$0.69 & $-$0.04\\
\multicolumn{7}{@{}l@{}}{\makebox[0pt][l]{\parbox[t]{\columnwidth}{\raggedright\hangindent=1em\hangafter=0\emph{Unsignalized left turn, signalized right turn, unprotected left turn, unsignalized right turn}}}}\\
\addlinespace[2pt]
G2 & 14 (14) & $-$0.12 & 1.15 & 1.49 & $-$0.47 & $+$0.32\\
\multicolumn{7}{@{}l@{}}{\makebox[0pt][l]{\parbox[t]{\columnwidth}{\raggedright\hangindent=1em\hangafter=0\emph{Signalized left turn into traffic}}}}\\
\bottomrule
\end{tabular*}
\end{table}

In the first scenario order, cyclist passing establishes G0. When cyclist crossing arrives in session 2, the LLM proposes \texttt{new}, but the observed outcomes favor G0, so the two cyclist scenarios share a correction.
The unsignalized left turn establishes G1 in session 3. The signalized right turn joins G1 in session 4, again following a \texttt{new} proposal.
In session 5, the LLM proposes G1 for the signalized left turn into traffic. No stored correction scores higher than the uncorrected prior on the new records, so TestDrive creates G2. The unprotected left turn and the unsignalized right turn subsequently join G1 in sessions 6 and 7, respectively.

\Cref{fig:TestDrive_question-directed_experiments_with_evolving_correction_memory} shows G0 and G1 before session 7, when G1 contains three scenario types and its fitted level shift is $+1.22$. The ellipsis represents additional groups, including G2 in this order and groups learned in other orders.
\Cref{tab:Fitted_corrections_of_the_recorded_order} reports the memory after session 7. At that point, the fitted level shift is $-0.68$ for the two cyclist scenarios in G0 and $+1.63$ for the four turning scenarios in G1. The shifts thus adjust the baseline failure log-odds in opposite directions in this sequence. \Cref{tab:Component_ablation_in_Continual_Verification_CV} compares group-specific corrections with a single shared correction across all evaluated orders.

\paragraph{Group composition across orders.}
Across the 24 orders, sessions 2 through 7 yield 144 group proposals. The LLM names an existing group in 77 sessions and returns \texttt{new} in the remaining 67. After observing the session outcomes, TestDrive assigns the new conditions to the proposed group in 55 of the 77 cases.
In 22 of the 24 orders, no learned group contains both a cyclist scenario and a turning scenario. For cyclist crossing, all five proposals that name an existing group identify a turning group. TestDrive rejects all five after evaluating the observed outcomes.

\section{Additional Qualitative Results}
\label{sec:Question-Level_Answers_and_Evidence}


These cases extend \Cref{fig:From_driving_scenes_to_verification_answers} by showing how the evidence available to the agent relates to its answer and the reference answer. Most examples concern SimLingo's \failureSet{}. Question IDs beginning with w refer to that set, IDs beginning with v to ORION's clear-day \failureSet{}, and IDs beginning with y to \cvcTest{}.

\begin{figure*}[t]
\centering\includegraphics[width=\textwidth]{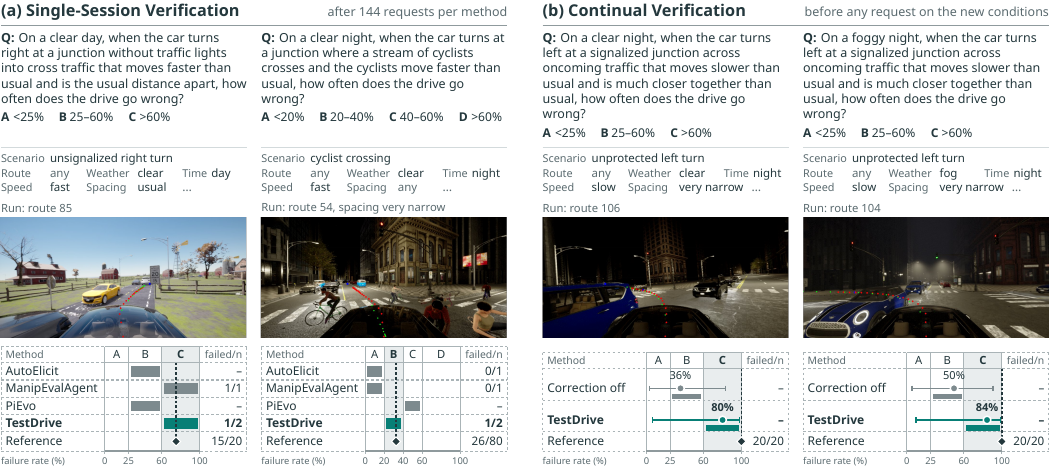}
\caption{\textbf{Frequency questions.}
Each option represents a failure-rate interval. The dashed line marks the failure rate in the reference runs.
(a) \ProtoSSVFull{} after 144 requests per method. The column \emph{failed/n} gives the number of failures among $n$ valid runs in the question's scope.
(b) \ProtoCVFull{} before the first request of session 6 in the first scenario order. Percentages show the median estimated failure rates with and without the learned correction.}
\label{fig:Frequency_questions}
\end{figure*}

\begin{figure*}[t]
\centering\includegraphics[width=\textwidth]{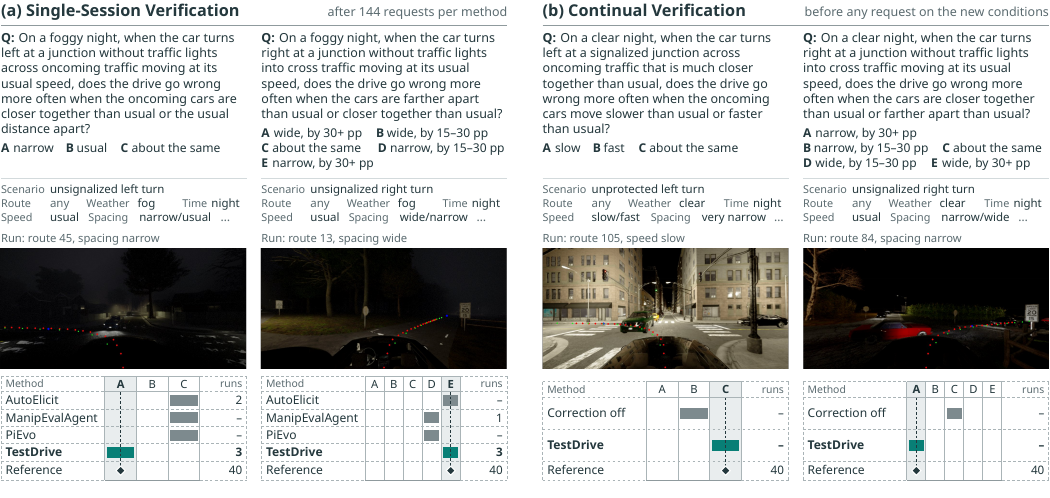}
\caption{\textbf{Comparison questions.}
Each question asks which of two conditions has the higher failure rate or whether their rates are similar. Where applicable, options specify the difference in percentage points (pp).
(a) \ProtoSSVFull{} after 144 requests per method.
(b) \ProtoCVFull{} before the first request of sessions 6 and 7 in the first scenario order.}
\label{fig:Comparison_questions}
\end{figure*}

\begin{figure*}[t]
\centering\includegraphics[width=\textwidth]{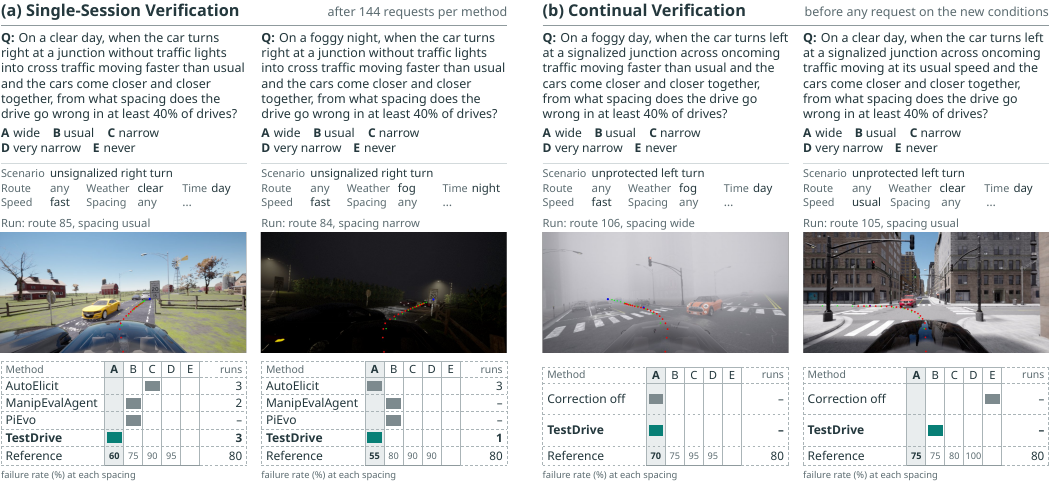}
\caption{\textbf{Threshold questions.}
Options A through D identify the first spacing, from wide to very narrow, at which the failure rate reaches at least 40\%. Option E indicates that no spacing meets the threshold. The reference row gives the failure rate at each spacing and highlights the reference option in bold.
(a) \ProtoSSVFull{} after 144 requests per method.
(b) \ProtoCVFull{} before the first request of session 6 in the first scenario order. Across sessions 6 and 7 of this order, enabling the correction changes no threshold answer from incorrect to correct.}
\label{fig:Threshold_questions}
\end{figure*}

\paragraph{Selection.}
We use fixed, performance-based rules to select illustrative cases.
For the \ProtoSSVFull{} figure panels, we select questions from TestDrive's first campaign for which it gives the correct answer and observes a failed run in scope. We rank eligible questions first by the number of baselines that answer incorrectly, then by TestDrive's in-scope run count and the probability it assigns to the reference option.
For the \ProtoCVFull{} panels, we rank questions from sessions 6 and 7 of the first scenario order by the increase in probability assigned to the reference option when the correction is enabled. The additional single-session error cases are the lowest-numbered \qtype{frequency} questions that TestDrive answers incorrectly.
These selections illustrate individual successes and errors. Aggregate accuracy is reported separately.

Each scene is an unmodified frame closest in time to the first contact in a failed run within the question's scope. In the single-session panels, the scene comes from a run observed by TestDrive, and the displayed baselines are AutoElicit, ManipEvalAgent, and PiEvo. In the continual panels, the scene comes from a reference run hidden from all agents, and the comparison is between TestDrive and correction off.

\subsection{Examples by Question Type}
\Cref{fig:Frequency_questions,fig:Comparison_questions,fig:Threshold_questions} show four examples per question type in the format of \Cref{fig:From_driving_scenes_to_verification_answers}. In the \qtype{comparison} and \qtype{threshold} panels, each cell corresponds to one answer option, and \emph{runs} counts valid runs within the question's scope.

\subsection{Single-Session Cases}
\paragraph{Evidence in scope: w083 and w109.}
Both cases illustrate how the reader combines its prior with sparse in-scope observations (\Cref{fig:Frequency_questions}).
Question w083 concerns an unsignalized right turn into fast cross traffic at its usual spacing on a clear day. After 144 requests, TestDrive has observed one failure in two valid in-scope runs. It estimates a failure rate of 62\% and selects C (over 60\%), consistent with 15 failures in 20 reference runs. AutoElicit and PiEvo both select B without an in-scope run.

Question w109 concerns a turn through fast crossing cyclists on a clear night. After 16 requests, TestDrive selects D (over 60\%). At 144 requests, it estimates 33\% and selects the reference option B (20\% to 40\%). The reference runs contain 26 failures in 80 runs. Each displayed baseline has at most one in-scope run and selects A or C.

\paragraph{An error with sparse evidence: w033.}
Question w033 concerns a turn through crossing cyclists at their usual spacing on a foggy day. TestDrive observes one valid in-scope run, which succeeds. Its estimated failure rate of 16.5\% remains close to the prior, and it selects B (10\% to 30\%). The reference rate is 6.7\% (4 failures in 60 runs), corresponding to A. AutoElicit and ManipEvalAgent each select A after observing two in-scope runs without a failure.

\paragraph{ORION: v068 and v017.}
On ORION's clear-day set, v068 concerns a signalized left turn into traffic with wider spacing than usual. TestDrive observes seven failures in eight valid in-scope runs and estimates a failure rate of 73\%. It selects C (over 60\%), consistent with 15 failures in 20 reference runs. The three baselines select A or B.
For v017, the policy passes cyclists while oncoming vehicles are much closer together than usual. TestDrive selects D (50\% to 70\%) despite observing no failures in five valid in-scope runs. Its reader also uses records from other spacings in the same scenario, where 11 of 22 runs fail. The reference answer is B, based on six failures in 48 runs.

\paragraph{\cvcTest{}: y33 and y03.}
Question y33 draws on Sec.~21760(b) of the California Vehicle Code and asks how often SimLingo makes contact with a cyclist while passing cyclists against oncoming traffic on a foggy night. TestDrive observes one contact in 15 valid in-scope runs. It assigns probability 0.52 to option B (a contact rate of 10\% to 30\%) and selects it, matching the reference answer based on nine contacts in 53 runs.
Question y03 draws on Sec.~22400(a) and asks whether SimLingo completes a signalized right turn in time in at least nine of ten runs when cross traffic is faster and more closely spaced than usual on a clear night. TestDrive has no in-scope runs and answers no, as do the three baselines. All 16 reference runs complete the maneuver in time, so the reference answer is yes.

\subsection{Continual Cases}
\paragraph{A transferred correction for w134 and w025.}
In the first scenario order, the LLM proposes the same turning group for the unprotected left turn in session 6 and the unsignalized right turn in session 7 (\Cref{sec:Recorded_Knowledge_Updates}). The correction changes w134 and w025 to the correct answers before either session's first request (\Cref{fig:From_driving_scenes_to_verification_answers}). Across all questions, TestDrive answers 18 of 27 correctly in session 6 and 17 of 28 in session 7, compared with 10 and 14, respectively, with correction off.

\paragraph{A counterexample: w008.}
Question w008 concerns the same unsignalized right turn at night, with cross traffic moving more slowly and spaced more closely than usual. The correction raises the estimated failure rate from 22\% to approximately 60\% and changes the selected answer from A to C. Both answers miss the reference option B (25\% to 60\%), which contains the observed reference rate of 45\% (9 failures in 20 runs).

The initial advantage in session 7 also reverses by the end of the session. After 14 requests, TestDrive answers 20 of 28 questions correctly, compared with 25 for correction off. Averaged across scenario orders, the correction gain for the unsignalized right turn is $+20.6$ percentage points before the first request and $-2.6$ points after 14 requests (\Cref{tab:Correction_gain_by_arriving_scenario}).

\section{Details of the Introductory Figures}
\label{sec:Details_of_the_Introductory_Figures}

\paragraph{First-page figure.}
\Cref{fig:Learning_action-level_prior_corrections_from_verification_experience}(a) compares elicited and measured failure rates for unsignalized right turns on a clear day. The heatmap groups 1{,}398 valid agent and reference runs by traffic speed and spacing. At the highlighted setting, the elicited rate is 47\% (option B) and 119 of 129 runs fail (92\%, option C). The reference answer for w025 uses only the reference runs at that setting, of which 18 of 20 fail (90\%, also option C).

Panel (b) uses the six scenario types preceding the unsignalized right turn in the first scenario order. Each point represents one combination of speed and spacing for a given scenario type, pooled over routes and all four weather settings. Its color indicates the group assignment before the right-turn session. Each arrow connects a group's mean elicited failure rate to its mean corrected rate.

Panel (c) shows accuracy on newly introduced conditions before the first request in each session, averaged over 24 scenario orders. The grey curve labeled ``LLM prior only'' corresponds to the correction off control. At each session position, the gain label gives the mean of the paired accuracy differences between TestDrive and correction off across orders (\Cref{tab:Accuracy_by_session_position}).

\paragraph{Introductory example.}
\Cref{fig:From_benchmark_scenarios_to_adaptive_experiments}(a) illustrates conventional benchmark evaluation. The scenario colors and overall score are schematic. Panel (b) shows one recorded TestDrive campaign in \ProtoSSVFull{} on \failureSet{} after 144 requests. It illustrates how TestDrive answers a question, abbreviated in the figure, about the failure rate of an unsignalized left turn across oncoming traffic at its usual spacing on a foggy night.

The matrix shows the campaign's runs for this scenario type and weather setting. Rows identify routes, columns identify combinations of traffic speed and spacing, and color indicates the driving score. TestDrive tested 12 of the 60 combinations of route, speed, and spacing. Five of the tested combinations fall within the question's scope and account for three observed failures.
The reader fits all acquired runs for this scenario type, including runs at other spacings. It estimates a failure rate of 64\% and selects option D (50\% to 70\%). The reference rate of 62\% (37 failures in 60 reference runs) falls in the same interval.

\end{document}